\documentclass{article}

\usepackage{iclr2027_conference,times}

\usepackage{amsmath,amsfonts,bm}

\def\eqref#1{equation~\ref{#1}}
\def\1{\bm{1}}

\DeclareMathAlphabet{\mathsfit}{\encodingdefault}{\sfdefault}{m}{sl}
\SetMathAlphabet{\mathsfit}{bold}{\encodingdefault}{\sfdefault}{bx}{n}

\usepackage{graphicx}
\usepackage{url}
\usepackage{booktabs}
\usepackage{tabularx}
\usepackage{array}
\usepackage{float}
\usepackage{algorithm}
\usepackage{algpseudocode}
\usepackage[section]{placeins}
\usepackage{hyperref}
\usepackage{enumitem}
\usepackage{xcolor}
\usepackage{colortbl}
\usepackage{tikz}
\usetikzlibrary{patterns.meta,decorations.pathreplacing,arrows.meta}
\usepackage{amsthm}
\usepackage{amssymb}

\newtheorem{definition}{Definition}
\newtheorem{proposition}{Proposition}

\newcommand{\pending}{\textcolor{gray}{--}}
\definecolor{defaultgray}{gray}{.9}

\newcolumntype{Y}{>{\centering\arraybackslash}X}
\newcommand{\method}{\mbox{\textsc{PickPack}}}
\newcommand{\pick}{\textsc{Pick}}
\newcommand{\pack}{\textsc{Pack}}

\algrenewcommand{\algorithmiccomment}[1]{\hfill{\footnotesize(#1)}}

\title{\method{}: Scaling Context Extension to\\ Millions of Tokens with Sparse Attention}

\author{%
\kern-\tabcolsep
Kumar Krishna Agrawal\textsuperscript{1,*}\hspace{0.45em}%
Vihaan Thaker\textsuperscript{2,*}\hspace{0.45em}%
Keshaw Ranjan\textsuperscript{2}\hspace{0.45em}%
Prithvi Dixit\textsuperscript{1}\hspace{0.45em}%
Aditya Desai\textsuperscript{2}\kern-\tabcolsep \\[2pt]
\kern-\tabcolsep\textsuperscript{1}University of California, Berkeley, USA \\
\kern-\tabcolsep\textsuperscript{2}Indian Institute of Technology Bombay, India
}

\iclrfinalcopy

\begin{document}

\maketitle
\begingroup
\makeatletter
\long\def\@makefntext#1{\noindent#1}
\makeatother
\footnotetext{\textsuperscript{*}Equal contribution. Correspondence: \href{mailto:kagrawal@berkeley.edu}{\texttt{kagrawal@berkeley.edu}}}
\endgroup
\lhead{}
\renewcommand{\headrulewidth}{0pt}
\suppressfloats[t]

\begin{abstract}
    Due to a growing range of applications, long-context processing and long-form generation with AI are becoming increasingly common, particularly with the transition to agentic workloads. Agents are long-lived, continuously produce and consume streams of tokens, and base their subsequent responses on their entire interaction history; multi-agent systems can further amplify this token volume. Models capable of processing long contexts are therefore increasingly necessary, but training with larger context windows is expensive, so most models are trained with windows of 32K to 256K tokens. Application demands can extend to millions of tokens, which creates a need for training-free context extension. Training-free context extension presents two key challenges: (1) \emph{out-of-distribution context embeddings}, where unseen context lengths can shift attention distributions away from those seen during training, and (2) \emph{computational complexity}, since attention's quadratic cost makes processing millions of tokens expensive. We propose \method{}, which addresses both challenges with two composable operators in a single FlashAttention pass: \pack{} maps every query--key pair to a relative position inside the trained window, and \pick{} uses the pre-softmax logits to dynamically decide which key blocks to skip. At 50\% sparsity, \method{} is more accurate than \pack{} alone on seven of eight Qwen3 model sizes and context lengths, and up to 1.2$\times$ faster. Against the recipes that released Qwen2.5, Qwen3.5, and Qwen3.8 models ship with, it is 1.0--11.0 points more accurate and up to 1.2$\times$ faster from 128K to one million tokens, and 11.6 points more accurate at four million tokens, 16$\times$ the trained window of Qwen3.5-9B. Code: \href{https://github.com/skylight-org/PickPack}{https://github.com/skylight-org/PickPack}
\end{abstract}

\section{Introduction}
\label{sec:intro}

Large language models are increasingly deployed in context-rich settings, particularly with the transition to agentic execution. Agentic and multi-agent systems ingest and produce large numbers of tokens, and each response is conditioned on the entire interaction history. For instance, agents interleave reasoning, planning, and tool use over many turns~\citep{yao2023react}, while coding agents operate over entire software repositories. Long-context benchmarks reflect this shift: coding agents are evaluated on contexts of up to millions of tokens~\citep{rando2025longcodebench}, and retrieval benchmarks place entire corpora of millions of tokens in the prompt~\citep{lee2024loft}. Serving such workloads therefore requires models whose context windows accommodate millions of tokens.

\begin{figure}[t]
  \centering
  \includegraphics[width=0.94\textwidth]{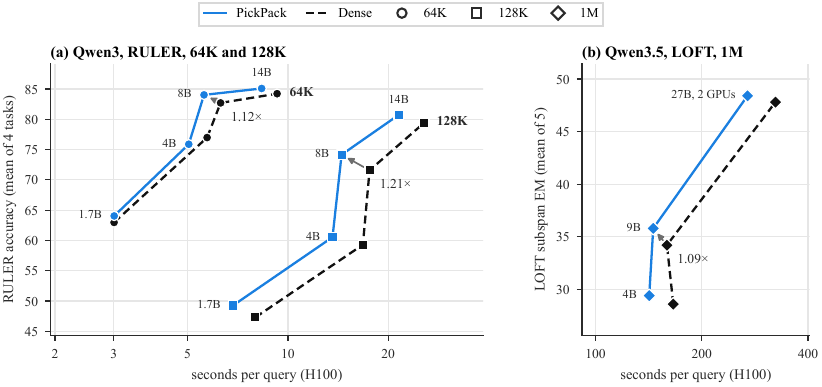}
  \caption{\textbf{\method{} makes context extension faster and more accurate.}
  We compare \method{} at 50\% sparsity with dense attention under the same
  position map~\citep{tang2026jetlong}, on a four-task RULER subset
  (Table~\ref{tab:sizes}) for Qwen3 base models at 64K and 128K \textbf{(a)} and on
  LOFT for Qwen3.5 at one million tokens, with 27B on two GPUs \textbf{(b)}.
  \method{} is up to 1.2$\times$ faster, and more accurate at
  three of the four sizes at 64K and at every size at 128K and 1M.}
  \label{fig:teaser} 
\end{figure}

Recent frontier open models, such as Kimi K3, DeepSeek-V4, and GLM-5.2, support context windows of one million tokens~\citep{kimi2026k3,deepseek2026v4,zai2026glm52}. Most open models, however, are trained with windows of $32$K to $256$K tokens. Qwen2.5 and Qwen3 are pretrained with $32$K-token windows~\citep{qwen2024qwen25,qwen2025qwen3}, and even Qwen2.5-7B-Instruct-1M, Qwen3.5, and Qwen3.8 are trained on sequences of up to $256$K tokens and reach one million tokens by extending the window at inference time~\citep{qwen2025qwen25m,qwen2026qwen35,qwen2026qwen38}. Extending training to substantially longer contexts is challenging for three reasons. First, the cost of attention in each forward and backward pass grows quadratically with context length, which makes long-context training expensive in both compute and memory. Second, genuine long-context training data are scarce~\citep{tang2026jetlong}. Third, extending the context during fine-tuning can degrade performance on shorter contexts~\citep{ding2024longrope,tang2026jetlong}, because the model's positional behavior is re-tuned for long inputs; LongRoPE, for example, needs an additional search over rescaling factors at short lengths to recover this performance~\citep{ding2024longrope}. These challenges make it attractive to extend the context window of a pretrained model at inference time, without additional training~\citep{peng2024yarn,jin2024selfextend,an2024dca,tang2026jetlong}. In this setting the checkpoint is fixed and only inference changes, so a single method applies to any released model, including models already trained for long context, which can be extended past their own window.

Training-free context extension needs to address two challenges. (1)~\emph{Out-of-distribution context embeddings.} Beyond the trained window, attention receives inputs unlike those it saw during training, for two reasons. First, beyond the trained window, rotary position embeddings~\citep{su2021roformer} reach rotation angles never seen during training~\citep{chen2023position,peng2024yarn}, so training-free methods map every relative position, or its rotation angle, back into the trained range~\citep{chen2023position,peng2024yarn,jin2024selfextend,an2024dca,tang2026jetlong}. Second, even after this mapping, attention still processes far more tokens than it saw in training, all compressed into a limited rotational space, and prior work shows that this raises the entropy of attention~\citep{han2024lminfinite,nakanishi2025ssmax}. (2)~\emph{Computational complexity.} Training-free extension does not reduce the cost of prefill, which still grows quadratically with the prompt length, and at million-token lengths attention becomes the most time-consuming step. In our measurements, dense prefill of Qwen2.5-7B takes 168.5 seconds at 512K tokens and 639 seconds at 1M tokens, $3.8\times$ longer for twice the tokens.

We address the first challenge with \pack{}, which remaps every relative position into the trained window, and the second with \pick{}, which decides inside the FlashAttention block-wise computation which key blocks to skip. The effect on prefill time is direct: skipping blocks of the attention matrix, that is, ignoring a set of keys for a set of queries, reduces the computation performed by FlashAttention. Moreover, we also find that sparsity helps to reduce the out-of-distribution problem: by restricting each query's attention to fewer keys, \pick{} brings the attention distribution closer to what the model saw in training. As a result, adding \pick{} on top of a fixed position map preserves or improves accuracy for every \pack{} recipe we test (Section~\ref{sec:exp-main}). We also measure the effect directly: in an in-window simulation of context extension (Section~\ref{sec:motivation}), sparsity reduces the error of the attention output (Section~\ref{sec:exp-error}). This is consistent with prior work: LM-Infinite~\citep{han2024lminfinite} bounds the attention context so that attention entropy stays within the range seen during training, and in an idealized model, length generalization provably holds when each prediction depends on only a few tokens within a bounded span~\citep{golowich2025sparsity}. 

We summarize our contributions below.
\begin{itemize}[leftmargin=*,itemsep=2pt,topsep=2pt]
  \item \textbf{\method{}.} We propose \method{}, which combines repositioning with
  hardware-aware sparsity. It runs two composable operators within the attention
  forward pass: \pack{} places each key block at positions inside the trained window,
  and \pick{} computes only the blocks that can contribute significantly to the
  attention output.
  \item \textbf{Accuracy and speed beyond the trained window.} \method{} improves
  accuracy and reduces prefill cost over state-of-the-art context extension methods
  (Figure~\ref{fig:teaser} and Section~\ref{sec:experiments}). On Qwen3-8B at 128K, it
  is 2.05 points more accurate on RULER-13 than Jet-Long, the strongest training-free
  baseline, while running 1.21$\times$ faster, and 8.88 points more accurate with LogN
  scaling (Table~\ref{tab:maps}). On Qwen3.5-9B at one million tokens, it is 9.0 points
  more accurate on LOFT than the released YaRN recipe while running 1.09$\times$ faster
  (Table~\ref{tab:shipped}).
  \item \textbf{Extension far beyond prior work.} On Qwen3.5-9B at 4M tokens,
  16$\times$ its trained window, \method{} reaches 34.0 QAMPARI coverage against 22.4
  for YaRN (Table~\ref{tab:context}).
\end{itemize}
\section{Related Work}
\label{sec:related-work}

Prior work falls into four lines: training-free context extension, sparse
attention for prefill, token selection with remapped positions, and training for
length generalization.

\paragraph{Training-free context extension.}
\label{sec:rw-extension}
Position Interpolation compresses position indices into the trained
range~\citep{chen2023position}, and NTK-aware and dynamic NTK scaling rescale
the rotary base instead~\citep{bloc97ntk2023,emozilla2023dynamic}; YaRN
rescales the low-frequency rotary components and adds an attention
temperature~\citep{peng2024yarn}, and later variants refine the rescaling or
interpolate logits~\citep{tian2026mrrope,li2025gali}. Grouping maps reuse
trained positions: ReRoPE caps distances~\citep{su2023rerope},
Self-Extend groups distant tokens by floor division~\citep{jin2024selfextend},
and DCA splits attention into intra-chunk, successive-chunk, and inter-chunk
parts~\citep{an2024dca}. Length-adaptive maps set the grouping from the input
length~\citep{xu2025adagrope,dang2025self,zhang2026lampe}, and Jet-Long sets
the group size to $G=\lceil L/W\rceil$~\citep{tang2026jetlong}.
All of these compute dense attention under the new positions. \method{} uses
such a map as its \textsc{Pack} operator (Jet-Long's, DCA's, and a
three-region map, Appendix~\ref{app:extended-method}) and adds \textsc{Pick}.

\paragraph{Sparse attention for prefill.}
\label{sec:rw-sparsity}
A second line of work reduces the quadratic cost of prefill for inputs inside
the trained window. MInference assigns each head a sparse pattern, such as
vertical and slash lines, and estimates its indices from the last
queries~\citep{jiang2024minference}; FlexPrefill and XAttention keep blocks
until their estimated attention mass reaches a threshold, from query-aware
patterns and antidiagonal scores respectively~\citep{lai2025flexprefill,xu2025xattention};
and SampleAttention and SpargeAttn filter blocks from sampled queries or
compressed query and key representatives~\citep{zhu2024sampleattention,zhang2025spargeattn}.
SpargeAttn additionally skips a block inside the FlashAttention
loop~\citep{dao2022flashattention} when its scores fall far below the running
maximum~\citep{zhang2025spargeattn}, and BLASST uses this test on its
own~\citep{yuan2026blasst}. BLASST's test is one valid \textsc{Pick} operator, and the one we use in our experiments. Unlike BLASST, we apply it beyond the trained window, to the logits under the position map, and study its effect on accuracy as well as on cost. Decode-time sparsity and KV-cache eviction~\citep{xiao2024streamingllm,zhang2023h2o,li2024snapkv,tang2024quest,xiao2025duoattention,joshi2026inference}
reduce decoding cost by selecting or evicting cached entries. \pick{} also applies
during decoding, but it keeps the full cache and skips tiles by their scores under
the position map; it can therefore also run on a cache that eviction has reduced.

\paragraph{Selection with remapped positions.}
\label{sec:rw-selection}
Several training-free methods already combine token selection with remapping.
LM-Infinite attends to the initial and recent tokens with a capped distance and
can also keep the middle tokens with the largest scores~\citep{han2024lminfinite};
InfLLM, LongHeads, ReAttention, and InfiniteHiP select context blocks or tokens
and place them at shared or consecutive positions inside the trained
window~\citep{xiao2024infllm,lu2024longheads,liu2025reattention,lee2025infinitehip};
and Qwen2.5-1M serves DCA together with MInference, estimating MInference's
patterns under continuous positions because, as its authors report, DCA's
discontinuous positions disrupt them~\citep{qwen2025qwen25m}. These methods
either assign positions to what they select or select under positions that
attention does not use. \method{} instead fixes the positions with a
training-free map and selects inside the attention pass, from the scores under
that same map.

\paragraph{Training for length generalization.}
Other approaches change the model. Continued pretraining and fine-tuning extend
the window with long data~\citep{xiong2024effective,fu2024data,chen2024longlora,ding2024longrope},
as Qwen2.5-1M does up to 256K~\citep{qwen2025qwen25m}; sparse architectures are
trained with fixed or learned attention
patterns~\citep{child2019sparse,beltagy2020longformer,zaheer2020bigbird,yuan2025nsa,lu2025moba},
and sparse attention trained with an adaptive entmax generalizes to far longer
contexts~\citep{vasylenko2026longcontext};
and encodings and architectures without RoPE avoid rotation angles
altogether~\citep{press2022alibi,kazemnejad2023nope,katharopoulos2020linear,gu2023mamba}.
We focus on the training-free setting, in which the checkpoint is fixed and only
inference changes. A checkpoint trained for length can still be extended past
its own window with \method{}, as we do with Qwen2.5-7B-Instruct-1M.

\section{Motivation: Sparsity Recovers In-Distribution Attention}
\label{sec:motivation}

Context-extension methods remap relative positions into the range observed during
training. This keeps positional features in distribution, but many more keys still
compete for each query: compressing many tokens into the same trained range can
increase attention entropy and dilute the mass assigned to relevant
evidence~\citep{han2024lminfinite,nakanishi2025ssmax}. We hypothesize that sparsity
partly reverses this effect by removing competing keys.

Testing this hypothesis requires a reference computation. For sparse attention
inside the trained window, the natural reference is dense attention at the same
length, but extension beyond the window has no gold-standard
output. We therefore use an \emph{in-window simulation}. For a trained
window $W$, we choose an apparent window $\tilde{W}=W/G$ and a pair of inputs of lengths
$\tilde{W}$ and $W$ that contain the same task-relevant evidence and require the same next-token
target; the additional tokens are distractors. Applying a \pack{} recipe built for
window $\tilde{W}$ to the length-$W$ input simulates a $G\times$ extension, while dense
attention on the same input stays inside the trained window. With $\hat{o}_G$ the
attention output of the simulated extension and $o_W$ that of dense attention at
native positions, we measure the relative error
\begin{equation}
  \mathcal{E}_{\mathrm{sim}}(G) = \frac{\lVert \hat{o}_G - o_W \rVert_2}{\lVert o_W \rVert_2}.
  \label{eq:sim-error}
\end{equation}
A sparse extension supports our hypothesis when it reduces this error relative to its
dense counterpart. The error is only a proxy: additional context can
change the model's computation even when the evidence and target are fixed. We use
it as a micro-metric for context-extension mechanisms and report it for
$\pack{}_{\mathrm{JL}}$ in Section~\ref{sec:exp-error}.

\section{\method{}}
To implement \method{}, we make two changes to the FlashAttention kernel. First, the relative position of every query--key pair must stay within the trained window $W$. Second, the kernel must sparsify the attention computation without significant additional overhead. \pack{} handles the first change and \pick{} the second, and \method{} is their decoupled composition: we write $\pick{}\circ\pack{}_{X}$ for \pick{} applied under the \pack{} recipe $X$. By decoupled, we mean that the choice of \pick{} places no restriction on the choice of \pack{}, and vice versa.

\subsection{\pack{} algorithm}
Consider prefill over a context of $L>W$ tokens, where $W$ is the trained context window of the model. With rotary position embeddings~\citep{su2021roformer}, the raw attention score of the query at position $i$ for the key at position $j$ is
\begin{equation}
  z_{ij} = q_i^\top R_{\delta_{ij}}\, k_j /\sqrt{d},
  \qquad \delta_{ij}=i - j,
  \label{eq:rope-score}
\end{equation}
where $R_\delta$ is the RoPE rotation by $\delta$ and $d$ is the head dimension. The output of query $i$ is
\begin{equation}
  o_i=\sum_{j\le i}\frac{\exp\bigl(z_{ij}\bigr)}{\sum_{t\le i}\exp\bigl(z_{it}\bigr)}\,v_j ,
  \label{eq:dense-output}
\end{equation}
where $v_j$ is the value at position $j$. When $L>W$, $i-j$ can exceed $W-1$, beyond the range seen in training. A \pack{} recipe assigns new positions to each query--key pair to prevent this.

\begin{definition}[\pack{} recipe]
A \pack{} recipe for a trained context window $W$ is a pair of position maps
$\phi_q,\phi_k$ defined for every causal query--key pair
$0\leq j\leq i<L$. The recipe is valid if
\begin{equation}
  0\leq\phi_q(i,j)-\phi_k(i,j)\leq W-1
  \qquad\text{for all }0\leq j\leq i<L.
  \label{eq:valid-pack}
\end{equation}
Thus, a valid recipe maps every relative query--key position into the range
seen during training.
\end{definition}

Grouping-based approaches to context extension can be expressed as \pack{} recipes.
For example, let $w$, with $0<w<W$, be the local window, and let $G=\lceil L/W\rceil$. The Jet-Long recipe
$\pack{}_{\mathrm{JL}}$ is
\begin{equation}
  \bigl(\phi_q^{\mathrm{JL}}(i,j),\phi_k^{\mathrm{JL}}(i,j)\bigr)=
  \begin{cases}
    (i,\,j), & i-j<w,\\
    \bigl(\lfloor i/G\rfloor,\,\lfloor j/G\rfloor\bigr), & \text{otherwise}.
  \end{cases}
  \label{eq:pack-jl}
\end{equation}

\begin{proposition}
The Jet-Long recipe in equation~\ref{eq:pack-jl} is a valid \pack{} recipe.
\end{proposition}
\begin{proof}
For a local pair, the mapped displacement is $0\le i-j<w<W$. Otherwise, both
mapped positions lie in $\{0,\ldots,W-1\}$ because
$G=\lceil L/W\rceil$, and $\lfloor i/G\rfloor\geq\lfloor j/G\rfloor$ because
$i\geq j$, so their difference lies in $[0,W-1]$.
Therefore equation~\ref{eq:valid-pack} holds for every causal pair.
\end{proof}

Similarly, we can show that other methods such as DCA also provide mappings that are valid $\pack{}_{\mathrm{DCA}}$ recipes, as does the three-region recipe $\pack{}_{\mathrm{TR}}$ of Appendix~\ref{app:extended-method}.

\subsection{\pick{} algorithm}
\begin{algorithm}[t]
\caption{Prefill attention with \method{}. The local window and the remote
key blocks keep separate softmax statistics and are merged exactly by
equation~\ref{eq:lse-merge} (Appendix~\ref{app:method-executor}).}
\label{alg:pickpack-prefill}
\small
\begin{algorithmic}[1]
\Require query blocks $\{\mathbf{Q}_{c_i}\}$, key/value blocks
  $\{\mathbf{K}_{c_j},\mathbf{V}_{c_j}\}$; \pack{} recipe $(\phi_q,\phi_k)$ with
  local window $w$; threshold $\lambda$
\Ensure output blocks $\{\mathbf{O}_{c_i}\}$
\For{each query block $c_i$}
  \State $(\mathbf{O}^{\mathrm{loc}}_{c_i},\mathbf{z}^{\mathrm{loc}}_{c_i})\gets$
    dense attention over the local window, at native positions
    \Comment{local window}
  \State $\mathbf{u}\gets-\infty$, $\boldsymbol{\ell}\gets0$,
    $\mathbf{O}^{\mathrm{rem}}_{c_i}\gets0$
  \For{each causal key block $c_j$ outside the local window}
    \State $\mathbf{Z}\gets\mathbf{Z}^{\phi_q,\phi_k}_{c_i,c_j}$
      \Comment{mapped scores, equation~\ref{eq:blasst-score}}
    \State $\widetilde{\mathbf{m}}\gets\operatorname{rowmax}(\mathbf{Z})$,
      $\mathbf{u}'\gets\max(\mathbf{u},\widetilde{\mathbf{m}})$
      \Comment{tile and running maxima}
    \State \textbf{if} $\pi_{\lambda;\phi_q,\phi_k}(\mathbf{Z},\mathbf{u})=0$ \textbf{then continue}
      \Comment{skip tile, equation~\ref{eq:blasst-pick}}
    \State $\widetilde{\mathbf{P}}\gets\exp(\mathbf{Z}-\mathbf{u}')$
    \State $\boldsymbol{\ell}\gets e^{\mathbf{u}-\mathbf{u}'}\boldsymbol{\ell}
      +\operatorname{rowsum}(\widetilde{\mathbf{P}})$,
      $\mathbf{O}^{\mathrm{rem}}_{c_i}\gets\operatorname{diag}(e^{\mathbf{u}-\mathbf{u}'})\,
      \mathbf{O}^{\mathrm{rem}}_{c_i}+\widetilde{\mathbf{P}}\mathbf{V}_{c_j}$,
      $\mathbf{u}\gets\mathbf{u}'$
  \EndFor
  \State $\mathbf{O}^{\mathrm{rem}}_{c_i}\gets\operatorname{diag}(\boldsymbol{\ell})^{-1}
    \mathbf{O}^{\mathrm{rem}}_{c_i}$,
    $\mathbf{z}^{\mathrm{rem}}_{c_i}\gets\mathbf{u}+\log\boldsymbol{\ell}$
    \Comment{remote key blocks}
  \State $\mathbf{O}_{c_i}\gets$ merge of
    $(\mathbf{O}^{\mathrm{loc}}_{c_i},\mathbf{z}^{\mathrm{loc}}_{c_i})$ and
    $(\mathbf{O}^{\mathrm{rem}}_{c_i},\mathbf{z}^{\mathrm{rem}}_{c_i})$ by
    equation~\ref{eq:lse-merge}
\EndFor
\State \Return $\{\mathbf{O}_{c_i}\}$
\end{algorithmic}
\end{algorithm}

FlashAttention partitions the queries and keys into blocks
$\{\mathbf{Q}_{c_i}\}$ and $\{\mathbf{K}_{c_j}\}$. For each query block
$c_i$, it visits the causal key blocks $c_j$ in order. Fix a \pack{} recipe
$(\phi_q,\phi_k)$, and let
$\mathbf{X}^{\phi_q,\phi_k}_{c_i,c_j}$ denote the information available while
processing the current tile after applying those position maps, such as the
mapped attention scores. Let $\mathbf{s}^{\phi_q,\phi_k}_{c_i,c_j}$ summarize
the interaction of query block $c_i$ with the previously visited key blocks
under the same maps.

\begin{definition}[\pick{} recipe]
\label{def:pick-recipe}
A \pick{} recipe parameterized by a \pack{} recipe $(\phi_q,\phi_k)$ is an
online decision rule $\pi_{\phi_q,\phi_k}$ together with a state-update rule
$\mathcal{U}_{\phi_q,\phi_k}$. At tile $(c_i,c_j)$, the recipe produces
\begin{equation}
  d_{c_i,c_j}
  =\pi_{\phi_q,\phi_k}\!\left(
    \mathbf{X}^{\phi_q,\phi_k}_{c_i,c_j},
    \mathbf{s}^{\phi_q,\phi_k}_{c_i,c_j}
  \right)
  \in\{0,1\},
  \label{eq:pick-decision}
\end{equation}
where $d_{c_i,c_j}=1$ keeps the tile and $d_{c_i,c_j}=0$ skips it. It then
updates its summary state according to
\begin{equation}
  \mathbf{s}^{\phi_q,\phi_k}_{c_i,c_j+1}
  =\mathcal{U}_{\phi_q,\phi_k}\!\left(
      \mathbf{s}^{\phi_q,\phi_k}_{c_i,c_j},
      \mathbf{X}^{\phi_q,\phi_k}_{c_i,c_j},
      d_{c_i,c_j}
    \right).
  \label{eq:pick-state}
\end{equation}
A \pick{} recipe is \emph{FlashAttention-compatible} if both rules are
evaluated within the existing tile loop, require no additional pass over the
queries or keys, and maintain only fixed-size state per query block,
independent of the number of previously visited key blocks.
\end{definition}

Thus, a FlashAttention-compatible \pick{} recipe can decide whether to keep a
tile using only information computed under its chosen $(\phi_q,\phi_k)$ maps
for the current tile and a compact summary of the tiles encountered so far.

We can define many simple \pick{} recipes and parameterize them with various \pack{} recipes. In our experiments, we use the \pick{} recipe based on BLASST~\citep{yuan2026blasst}. We explain it in detail below. Any valid \pick{} and \pack{} recipes can be composed together.

\subsection{\method{} with BLASST-style sparsity}
Fix a
\pack{} recipe $(\phi_q,\phi_k)$ and a threshold $\lambda\in(0,1)$. For a
query token $r$ in block $c_i$ and a key token $t$ in block $c_j$, let
\begin{equation}
  \mathbf{Z}^{\phi_q,\phi_k}_{c_i,c_j}[r,t]
  =
  \frac{
    \mathbf{q}_r^\top
    R_{\phi_q(r,t)-\phi_k(r,t)}
    \mathbf{k}_t
  }{\sqrt{d}}
  \label{eq:blasst-score}
\end{equation}
be its mapped attention score. BLASST instantiates the current-tile
information and summary state from Definition~\ref{def:pick-recipe} as
$\mathbf{X}^{\phi_q,\phi_k}_{c_i,c_j}=\mathbf{Z}^{\phi_q,\phi_k}_{c_i,c_j}$ and
$\mathbf{s}^{\phi_q,\phi_k}_{c_i,c_j}=\mathbf{u}^{\phi_q,\phi_k}_{c_i,c_j}$,
where $u^{\phi_q,\phi_k}_r$ is the largest mapped score among the previously
kept key blocks for row $r$, initialized to $-\infty$. From the current-tile
information, define
$\widetilde{m}^{\phi_q,\phi_k}_r=\max_{t\in c_j}\mathbf{X}^{\phi_q,\phi_k}_{c_i,c_j}[r,t]$
as the mapped tile maximum of row $r$. The decision rule is
\begin{equation}
  \pi_{\lambda;\phi_q,\phi_k}\!\left(
    \mathbf{X}^{\phi_q,\phi_k}_{c_i,c_j},
    \mathbf{s}^{\phi_q,\phi_k}_{c_i,c_j}
  \right)
  =
  \mathbb{I}\!\left[
    \max_{r\in c_i}\left(
      \widetilde{m}^{\phi_q,\phi_k}_r
      -s^{\phi_q,\phi_k}_r
    \right)
    \geq \log\lambda
  \right]
  =d_{c_i,c_j}.
  \label{eq:blasst-pick}
\end{equation}
Its state-update rule is
\begin{equation}
  \mathcal{U}_{\lambda;\phi_q,\phi_k}\!\left(
    \mathbf{s}^{\phi_q,\phi_k}_{c_i,c_j},
    \mathbf{X}^{\phi_q,\phi_k}_{c_i,c_j},
    d_{c_i,c_j}
  \right)_r
  =
  \begin{cases}
    \max\!\left(
      s^{\phi_q,\phi_k}_r,
      \widetilde{m}^{\phi_q,\phi_k}_r
    \right), & d_{c_i,c_j}=1,\\
    s^{\phi_q,\phi_k}_r, & d_{c_i,c_j}=0,
  \end{cases}
  =s^{\phi_q,\phi_k}_{c_i,c_j+1,r}.
  \label{eq:blasst-state}
\end{equation}
We keep a tile if any row has a tile maximum within
$\log(1/\lambda)$ of its running maximum; otherwise, we skip its
exponentiation and probability--value product.
Algorithm~\ref{alg:pickpack-prefill} gives the prefill procedure.

\begin{proposition}
For any valid \pack{} recipe $(\phi_q,\phi_k)$, the pair
$(\pi_{\lambda;\phi_q,\phi_k},
\mathcal{U}_{\lambda;\phi_q,\phi_k})$ defined in
equations~\ref{eq:blasst-pick} and~\ref{eq:blasst-state} is a
FlashAttention-compatible \pick{} recipe parameterized by those maps.
\end{proposition}
\begin{proof}
The decision uses only the current score tile computed under
$(\phi_q,\phi_k)$ and the running row maximum maintained under the same maps
by the online softmax. Its state consists of one scalar per query row and is
therefore independent of the number of previously visited key blocks. Both
the decision and state update occur inside the existing tile loop and require
no additional pass over the queries or keys. Hence the recipe satisfies the
definition of FlashAttention compatibility.
\end{proof}

\paragraph{Decoding.} The same rule applies to decoding. A decode step is a single
query row attending to the cached keys under the same \pack{} positions, and the
decision in equation~\ref{eq:blasst-pick} needs only that row's mapped scores on the
current tile and its running maximum. \pick{} therefore runs inside the decode
attention loop without modification.

\subsection{\method{} with LogN scaling}
\label{sec:logn}
A valid \pack{} recipe keeps every relative position within the trained window,
but it does not change the number of keys that each query attends to. The query
at position $i$ normalizes over $i+1$ keys in equation~\ref{eq:dense-output}, and
when $L>W$ this number exceeds any seen in training, so the softmax spreads its
mass over more keys and flattens. LogN scaling~\citep{bai2023qwen,nakanishi2025ssmax}
counters this by sharpening the attention of each query in proportion to the
logarithm of its context length.

\begin{definition}[LogN scaling]
\label{def:logn}
For a trained context window $W$, the LogN factor of the query at position $i$ is
\begin{equation}
  \tau(i)=\max\!\left(1,\ \frac{\log(i+1)}{\log W}\right),
  \label{eq:logn}
\end{equation}
and LogN scaling replaces the query $\mathbf{q}_i$ by $\tau(i)\,\mathbf{q}_i$.
\end{definition}

Since $\tau(i)=1$ for $i<W$, LogN scaling leaves the model unchanged inside its
trained window. Under a \pack{} recipe $(\phi_q,\phi_k)$, the mapped score of
equation~\ref{eq:blasst-score} becomes
\begin{equation}
  \widetilde{\mathbf{Z}}^{\phi_q,\phi_k}_{c_i,c_j}[r,t]
  =
  \frac{
    \tau(r)\,\mathbf{q}_r^\top
    R_{\phi_q(r,t)-\phi_k(r,t)}
    \mathbf{k}_t
  }{\sqrt{d}}
  =\tau(r)\,\mathbf{Z}^{\phi_q,\phi_k}_{c_i,c_j}[r,t].
  \label{eq:logn-score}
\end{equation}
The factor depends only on the native position $r$ of the query, so LogN scaling
leaves the maps $(\phi_q,\phi_k)$, and hence the validity of the recipe, unchanged:
\pack{} controls which relative positions attention sees, and LogN scaling
controls how sharply it weighs them. Because the rotation $R$ is linear, scaling
each query once before the maps are applied scales all of its rotated copies, so
the local window and the remote key blocks of
Algorithm~\ref{alg:pickpack-prefill} share the same factor. If a \pack{} recipe
has its own attention temperature, as DCA does, \method{} replaces it with LogN
scaling rather than applying both, while the dense \pack{} baselines keep the
temperature of their own recipe.

\begin{proposition}
For any valid \pack{} recipe $(\phi_q,\phi_k)$ and threshold $\lambda$, the
BLASST-style \pick{} recipe of equations~\ref{eq:blasst-pick}
and~\ref{eq:blasst-state}, evaluated on the scaled scores
$\mathbf{X}^{\phi_q,\phi_k}_{c_i,c_j}=\widetilde{\mathbf{Z}}^{\phi_q,\phi_k}_{c_i,c_j}$,
is a FlashAttention-compatible \pick{} recipe.
\end{proposition}
\begin{proof}
Because $\tau(r)$ depends only on the position of query row $r$, it is applied to
the query block before the tile loop, with no change to the kernel and no pass
over the keys. Inside the loop, the decision and state update are unchanged, and
the state remains one scalar per query row.
\end{proof}

LogN scaling does change which tiles \pick{} keeps. It multiplies the gap
$\widetilde{m}^{\phi_q,\phi_k}_r-s^{\phi_q,\phi_k}_r$ in
equation~\ref{eq:blasst-pick} by $\tau(r)\geq1$, so a fixed threshold $\lambda$
skips at least as many tiles. We therefore calibrate $\lambda$ with LogN scaling
applied.
\section{Experiments}
\label{sec:experiments}

\subsection{Setup}
\label{sec:exp-setup}\label{sec:experiment-setup}

\paragraph{Models.} Our controlled experiments use the Qwen3 base
models~\citep{qwen2025qwen3} with 1.7B, 4B, 8B, and 14B parameters, each trained
with a window of $W=32$K tokens, which we extend to 64K and 128K at inference time
without fine-tuning. We follow the setting of \citet{tang2026jetlong}, which lets
us compare with the baselines they report. We also use the post-trained
Qwen3-8B, to study sparsity after instruction tuning, and
Llama-3-8B-Instruct~\citep{dubey2024llama3} ($W=8$K), which we extend to 32K and
64K, to compare with other selection-and-remapping methods. We compare with the recipes that released
long-context models ship with on Qwen2.5-7B-Instruct ($W=32$K, YaRN $\times$4;
\citealp{qwen2024qwen25}), \mbox{Qwen2.5-7B-Instruct-1M} ($W=256$K, DCA;
\citealp{qwen2025qwen25m}), and Qwen3.5-4B, 9B, and 27B and \mbox{Qwen3.8-27B} ($W=256$K,
YaRN $\times$4; \citealp{qwen2026qwen35,qwen2026qwen38}). We also extend
Qwen3.5-9B by 16$\times$, to four million tokens.

\paragraph{\pack{} recipes and baselines.} We use three \pack{}
recipes: $\pack{}_{\mathrm{JL}}$ (equation~\ref{eq:pack-jl}),
$\pack{}_{\mathrm{DCA}}$~\citep{an2024dca}, and $\pack{}_{\mathrm{TR}}$, a
three-region recipe (Appendix~\ref{app:extended-method}). For
$\pack{}_{\mathrm{JL}}$ and $\pack{}_{\mathrm{DCA}}$ we use the hyperparameters of
\citet{tang2026jetlong}. On the Qwen3 base models, the baselines are no
extension and three training-free methods,
Dynamic NTK~\citep{emozilla2023dynamic}, YaRN~\citep{peng2024yarn}, and
Self-Extend~\citep{jin2024selfextend}, whose scores we take from
\citet{tang2026jetlong}. On Llama-3-8B-Instruct, the baselines are two
training-free selection-and-remapping methods, InfLLM~\citep{xiao2024infllm} and
ReAttention~\citep{liu2025reattention}, which we run with their released code and
configurations, using the same prompts, chat template, and greedy decoding as
\method{}.

\paragraph{Benchmarks.} We evaluate on three suites.
(i) RULER~\citep{hsieh2024ruler} tests retrieval and aggregation over synthetic
long inputs. We report three averages over its tasks. RULER-13 averages all
thirteen tasks, as in \citet{tang2026jetlong}. RULER-4 averages four hard tasks:
the second multi-key retrieval task (MK2), variable tracking (VT), frequent-word
extraction (FWE), and the first question-answering task (QA1); we use it to
compare model sizes and selection-and-remapping methods. Needles averages
passkey, multi-query (MQ), and multi-value (MV) retrieval, and we use it for
released models.
(ii) LOFT~\citep{lee2024loft} tests retrieval-augmented question answering over
real corpora and serves as our application benchmark. We report subspan exact
match averaged over five of its datasets (NQ, HotpotQA, MuSiQue, QAMPARI, and
QUEST). From one to four million tokens, we also report answer coverage on
QAMPARI over 50 queries.
(iii) PG19~\citep{rae2019compressive} tests language modeling on books, for which
we report perplexity.
All generations use greedy decoding. Accuracies are in percent, and differences
are in points.

\paragraph{Implementation and timing.} We use BLASST~\citep{yuan2026blasst} as our
\pick{}, which we denote $\pick{}_{\mathrm{BL}}$, and implement \method{} on its kernel
for Hopper GPUs, a FlashAttention kernel whose tile
loop applies the \pick{} rule, and we apply the \pack{} position maps to its
scores. Speedup is the time of dense attention divided by that of
\method{}, measured on H100 GPUs unless noted, with batch size 1, per
query or for prefill alone. We calibrate the \pick{} threshold $\lambda$ per
task and length to 50\% sparsity (Appendix~\ref{app:extended-prelim}).

\subsection{Sparsity improves context extension}
\label{sec:exp-main}
We first test whether \pick{} helps regardless of the \pack{} recipe. We extend
Qwen3-8B base from 32K to 64K and 128K with $\pack{}_{\mathrm{JL}}$,
$\pack{}_{\mathrm{DCA}}$, and $\pack{}_{\mathrm{TR}}$, each run dense, with \pick{},
and with \pick{} and LogN scaling (Section~\ref{sec:logn}; Table~\ref{tab:maps}).
We observe that \pick{} keeps or improves every recipe, by up to 2.05 points, and
$\pick{}_{\mathrm{BL}}\circ\pack{}_{\mathrm{JL}}$ is 1.12--1.21$\times$ faster than dense
$\pack{}_{\mathrm{JL}}$. LogN scaling further improves
$\pick{}_{\mathrm{BL}}\circ\pack{}_{\mathrm{JL}}$, by 1.06 points at 64K and 6.83 at
128K, which makes it the most accurate method at both lengths, 9.13 points above
Self-Extend at 64K. With $\pack{}_{\mathrm{DCA}}$ and $\pack{}_{\mathrm{TR}}$, LogN
scaling lowers perplexity at 128K and keeps RULER accuracy within 2.3 points of
\pick{} alone. \pick{} thus composes with each \pack{} recipe at no cost in accuracy.

\providecommand{\nodelta}{\phantom{\,($+$0.00)}}
\begin{table}[H]
  \caption{\textbf{\method{} keeps or improves the quality of every \pack{} recipe,
  and with $\pack{}_{\mathrm{JL}}$ it runs 1.12--1.21$\times$ faster.} RULER-13 accuracy, PG19
  perplexity, and speedup (per query) for Qwen3-8B base
  ($W{=}32$K), with each recipe run dense, with \pick{} at 50--59\% sparsity, and with
  \pick{} and LogN scaling (+\,LogN; Section~\ref{sec:logn}), calibrated per task to 50\%
  sparsity; parentheses give the change from dense. $^\dagger$Reported by
  \citet{tang2026jetlong} in our setting; dashes: not reported.
  $\sim$Estimated from the $\pack{}_{\mathrm{JL}}$ timing, since the recipe does not
  change the kernel's cost.}
  \label{tab:maps}
  \centering
  \footnotesize
  \setlength{\aboverulesep}{0pt}
  \setlength{\belowrulesep}{0pt}
  \renewcommand{\arraystretch}{1.05}
  \setlength{\tabcolsep}{3pt}
  \begin{tabularx}{\textwidth}{@{}l|>{\hsize=1.5\hsize}Y>{\hsize=.7\hsize}Y>{\hsize=.8\hsize}Y
      |>{\hsize=1.5\hsize}Y>{\hsize=.7\hsize}Y>{\hsize=.8\hsize}Y@{}}
    \toprule
    & \multicolumn{3}{c|}{\textbf{64K}} & \multicolumn{3}{c}{\textbf{128K}}\\
    Method & RULER $\uparrow$ & PPL $\downarrow$ & Speedup
      & RULER $\uparrow$ & PPL $\downarrow$ & Speedup\\
    \midrule
    No extension
      & 66.06\nodelta & \phantom{0}9.18 &
      & \phantom{0}0.06\nodelta & 79.43 & \\
    Dynamic NTK$^\dagger$~\citep{emozilla2023dynamic}
      & 75.35\nodelta & \phantom{0}9.17 &
      & \pending & 10.50 & \\
    YaRN$^\dagger$~\citep{peng2024yarn}
      & 67.53\nodelta & 10.75 &
      & \pending & 10.16 & \\
    Self-Extend$^\dagger$~\citep{jin2024selfextend}
      & 76.64\nodelta & \phantom{0}8.77 &
      & \pending & \phantom{0}8.55 & \\
    \midrule
    $\pack{}_{\mathrm{DCA}}$~\citep{an2024dca}
      & 69.42\nodelta & \phantom{0}8.70 &
      & 64.47\nodelta & \phantom{0}8.65 & \\
    \quad$\pick{}_{\mathrm{BL}}\circ\pack{}_{\mathrm{DCA}}$
      & 69.29\,($-$0.13) & \phantom{0}8.71 & $\sim$1.1$\times$
      & 64.43\,($-$0.04) & \phantom{0}8.66 & $\sim$1.2$\times$\\
    \quad$\pick{}_{\mathrm{BL}}\circ\pack{}_{\mathrm{DCA}}$\,+\,LogN
      & 69.52\,($+$0.10) & \phantom{0}8.71 & \pending
      & 62.98\,($-$1.49) & \phantom{0}8.65 & \pending\\
    \midrule
    $\pack{}_{\mathrm{TR}}$ (App.~\ref{app:extended-method})
      & 77.82\nodelta & \phantom{0}8.75 &
      & 65.71\nodelta & \phantom{0}8.87 & \\
    \quad$\pick{}_{\mathrm{BL}}\circ\pack{}_{\mathrm{TR}}$
      & 78.03\,($+$0.21) & \phantom{0}8.74 & $\sim$1.1$\times$
      & 67.17\,($+$1.46) & \phantom{0}8.88 & $\sim$1.2$\times$\\
    \quad$\pick{}_{\mathrm{BL}}\circ\pack{}_{\mathrm{TR}}$\,+\,LogN
      & 75.79\,($-$2.03) & \phantom{0}8.67 & \pending
      & 66.17\,($+$0.46) & \phantom{0}8.59 & \pending\\
    \midrule
    $\pack{}_{\mathrm{JL}}$~\citep{tang2026jetlong}
      & 84.17\nodelta & \phantom{0}\textbf{8.63} &
      & 70.00\nodelta & \phantom{0}8.54 & \\
    \quad$\pick{}_{\mathrm{BL}}\circ\pack{}_{\mathrm{JL}}$
      & 84.71\,($+$0.54) & \phantom{0}\textbf{8.63} & 1.12$\times$
      & 72.05\,($+$2.05) & \phantom{0}\textbf{8.53} & 1.21$\times$\\
    \quad$\pick{}_{\mathrm{BL}}\circ\pack{}_{\mathrm{JL}}$\,+\,LogN
      & \textbf{85.77}\,($+$1.60) & \phantom{0}8.65 & \pending
      & \textbf{78.88}\,($+$8.88) & \phantom{0}8.56 & \pending\\
    \bottomrule
  \end{tabularx}
\end{table}

We then test whether this gain holds across model scale. We fix
$\pack{}_{\mathrm{JL}}$ and compare dense attention with \method{} on Qwen3 base
models from 1.7B to 14B at 64K and 128K, using RULER-4, the mean of four hard RULER
tasks (Table~\ref{tab:sizes}). \method{} is more accurate in seven of the eight
combinations of size and length, and it is up to 1.1$\times$ faster at 64K and about
1.2$\times$ faster at 128K. With LogN scaling, \method{} gains a further
2.78--9.28 points at 128K at every size, and at 64K it matches \method{} without
LogN to within one point or improves on it. The benefit of sparsity therefore holds across model
scale. Given these gains, we primarily use LogN scaling in later experiments, marked
+\,LogN.

\begin{table}[H]
  \caption{\textbf{\method{} is up to 1.2$\times$ faster and more
  accurate at seven of eight.} \mbox{RULER-4} accuracy (mean of the hard tasks MK2,
  VT, FWE, and QA1) and speedup (per query) for Qwen3 base
  models ($W{=}32$K) under $\pack{}_{\mathrm{JL}}$: dense, with \method{} at 47--50\%
  sparsity, and with LogN scaling (+\,LogN) at 50\%.}
  \label{tab:sizes}
  \centering
  \footnotesize
  \setlength{\aboverulesep}{0pt}
  \setlength{\belowrulesep}{0pt}
  \renewcommand{\arraystretch}{1.05}
  \setlength{\tabcolsep}{3pt}
  \begin{tabularx}{\textwidth}{@{}l|*{8}{Y}@{}}
    \toprule
    & \multicolumn{4}{c}{\textbf{64K}} & \multicolumn{4}{c}{\textbf{128K}}\\
    RULER-4 & \textbf{1.7B} & \textbf{4B} & \textbf{8B} & \textbf{14B}
      & \textbf{1.7B} & \textbf{4B} & \textbf{8B} & \textbf{14B}\\
    \midrule
    $\pack{}_{\mathrm{JL}}$
      & 62.98 & 76.98 & 82.70 & 84.22 & 47.30 & 59.30 & 71.58 & 79.45\\
    \quad$\pick{}_{\mathrm{BL}}\circ\pack{}_{\mathrm{JL}}$
      & \textbf{64.05} & 75.88 & \textbf{84.02} & \textbf{85.08}
      & 49.27 & 60.55 & 74.15 & 80.72\\
    \quad$\pick{}_{\mathrm{BL}}\circ\pack{}_{\mathrm{JL}}$\,+\,LogN
      & 63.12 & \textbf{79.77} & 83.80 & 85.02
      & \textbf{56.08} & \textbf{69.83} & \textbf{79.90} & \textbf{83.50}\\
    \midrule
    \quad(speedup)
      & 1.00$\times$ & 1.14$\times$ & 1.12$\times$ & 1.11$\times$
      & 1.17$\times$ & 1.23$\times$ & 1.21$\times$ & 1.19$\times$\\
    \bottomrule
  \end{tabularx}
\end{table}

\subsection{\texorpdfstring{\method{}}{PickPack} outperforms released long-context recipes}
\label{sec:exp-released}

To test whether \method{} helps models that already ship a long-context recipe, we
replace that recipe, YaRN at factor 4 or DCA with dense attention, with
$\pick{}_{\mathrm{BL}}\circ\pack{}_{\mathrm{JL}}$ on six Qwen2.5, Qwen3.5, and
Qwen3.8 models, at 128K to one million tokens (Table~\ref{tab:shipped}).
\method{} is more accurate on every model: by 1.0--11.0 points on Qwen2.5, 6.4--9.0
on Qwen3.5, and 7.0 on Qwen3.8-27B.

\method{} is also up to 1.2$\times$ faster than the released recipes, which run
dense attention. The gain holds on models trained with 256K windows and on
Qwen3.5, which mixes linear-attention and softmax-attention layers, so \method{}
can replace the released recipe at inference without training.

\begin{table}[htb]
  \caption{\textbf{Against the recipe each released model ships with, \method{} is
  1.0--11.0 points more accurate and up to 1.2$\times$ faster.} The released recipes
  are YaRN $\times$4 or DCA, both with dense attention; \method{} uses LogN scaling. Accuracy is on RULER
  needles (mean of passkey, multi-query, and multi-value) and on LOFT and QAMPARI
  (subspan exact match; LOFT is the mean of five datasets); speedups are per query,
  over dense attention. Qwen2.5-7B-Instruct beyond
  256K is in Appendix~\ref{app:experiments}.}
  \label{tab:shipped}
  \centering
  \footnotesize
  \setlength{\aboverulesep}{0pt}
  \setlength{\belowrulesep}{0pt}
  \renewcommand{\arraystretch}{1.15}
  \setlength{\tabcolsep}{4pt}
  \begin{tabularx}{\textwidth}{@{}l l l c|>{\hsize=.75\hsize}Y>{\hsize=1.5\hsize}Y>{\hsize=.75\hsize}Y@{}}
    \toprule
    Model ($W$) & Recipe & Benchmark & $L$ & Released & $\pick{}_{\mathrm{BL}}\circ\pack{}_{\mathrm{JL}}$\,+\,LogN & Speedup\\
    \midrule
    Qwen2.5-7B-Instruct (32K)    & YaRN $\times$4 & Needles & 128K & 81.7 & \textbf{89.7} & 1.03$\times$\\
                                 &                &         & 256K & 61.3 & \textbf{72.3} & 1.12$\times$\\
    Qwen2.5-7B-Instruct-1M (256K) & DCA           & Needles & 512K & 86.7 & \textbf{87.7} & 1.17$\times$\\
                                 &                &         & 1M   & 75.7 & \textbf{83.3} & 1.17$\times$\\
    \midrule
    Qwen3.5-4B (256K)            & YaRN $\times$4 & LOFT    & 1M   & 21.8 & \textbf{29.8} & 1.17$\times$\\
    Qwen3.5-9B (256K)            & YaRN $\times$4 & LOFT    & 1M   & 28.2 & \textbf{37.2} & 1.09$\times$\\
    Qwen3.5-27B (256K)           & YaRN $\times$4 & LOFT    & 1M   & 43.4 & \textbf{49.8} & 1.20$\times$\\
    \midrule
    Qwen3.8-27B (256K)           & YaRN $\times$4 & QAMPARI & 1M & 22.0 & \textbf{29.0} & 1.19$\times$\\
    \bottomrule
  \end{tabularx}
\end{table}

\subsection{\texorpdfstring{\method{}}{PickPack} scales to four million tokens}
\label{sec:exp-length}

To test how performance scales beyond one million tokens, we extend Qwen3.5-9B,
trained with a 256K window, to 1M, 2M, and 4M tokens (4$\times$, 8$\times$, and
16$\times$ its window), and compare \method{} with YaRN, the recipe it ships with, using a
YaRN factor matched to each length (Table~\ref{tab:context}). YaRN loses accuracy faster than \method{} as the context
grows: \method{}'s lead on needle retrieval grows from 2.1 points at 1M to 16.7 at
2M, and on QAMPARI from 3.8 points at 1M to 11.6 at 4M.

The gap is largest on multi-query and multi-value retrieval, where YaRN
falls from 56.3 to 37.5 between 1M and 2M while \method{} rises from 59.4 to 62.5.
\method{} is 1.09--1.22$\times$ faster at every length. The benefit of \method{}
grows with context length in both accuracy and speed.

\begin{table}[H]
  \caption{\textbf{\method{} scales better with context length than the released
  recipe.} Qwen3.5-9B (256K window) at 4$\times$, 8$\times$, and 16$\times$ its
  window: needle retrieval, as the mean of passkey, multi-query, and multi-value
  (Needles) and of multi-query and multi-value alone (MQ+MV), and LOFT QAMPARI
  coverage over 50 queries. Speedups are over dense attention at the query level
  (H200).}
  \label{tab:context}
  \centering
  \scriptsize
  \setlength{\aboverulesep}{0pt}
  \setlength{\belowrulesep}{0pt}
  \renewcommand{\arraystretch}{1.15}
  \setlength{\tabcolsep}{2.5pt}
  \begin{tabularx}{\textwidth}{@{}l|*{2}{>{\hsize=.9\hsize}Y>{\hsize=.95\hsize}Y>{\hsize=1.1\hsize}Y>{\hsize=1.05\hsize}Y|}>{\hsize=1.05\hsize}Y>{\hsize=.95\hsize}Y@{}}
    \toprule
    & \multicolumn{4}{c|}{\textbf{1M}} & \multicolumn{4}{c|}{\textbf{2M}}
      & \multicolumn{2}{c}{\textbf{4M}}\\
    Method & Needles & MQ+MV & QAMPARI & Speedup & Needles & MQ+MV & QAMPARI & Speedup
      & QAMPARI & Speedup\\
    \midrule
    YaRN
      & 70.8 & 56.3 & 45.8 & & 58.3 & 37.5 & 36.0 & & 22.4 & \\
    $\pick{}_{\mathrm{BL}}\circ\pack{}_{\mathrm{JL}}$
      & \textbf{72.9} & \textbf{59.4} & \textbf{49.6} & 1.09$\times$
      & \textbf{75.0} & \textbf{62.5} & \textbf{48.0} & 1.20$\times$
      & \textbf{34.0} & 1.22$\times$\\
    \bottomrule
  \end{tabularx}
\end{table}

\subsection{\texorpdfstring{\method{}}{PickPack} outperforms other Selection-and-Remapping methods}
\label{sec:exp-sparse-baselines}

To test whether \method{} competes with methods that already combine selection and remapping
for long context, we extend Llama-3-8B-Instruct, trained with an 8K window, to 32K
and 64K tokens (4$\times$ and 8$\times$ its window), and compare
$\pack{}_{\mathrm{JL}}$ and $\pick{}_{\mathrm{BL}}\circ\pack{}_{\mathrm{JL}}$ with LogN
scaling against InfLLM and ReAttention on RULER-4 (Table~\ref{tab:llama}). \method{} is the most
accurate method at both lengths, 24.66 points above ReAttention, the stronger
baseline, at 32K and 29.63 points above it at 64K. \method{} also improves on dense
$\pack{}_{\mathrm{JL}}$ by 8.70 points at 32K and 24.93 at 64K, where it gains on every
task.

\begin{table}[ht]
  \caption{\textbf{\method{} outperforms sparse-attention methods on Llama-3.}
  \mbox{RULER-4} accuracy (the hard tasks MK2, VT, FWE, and QA1, and their mean) for
  Llama-3-8B-Instruct ($W{=}8$K) at 4$\times$ and 8$\times$ its window, with
    \pick{} at 50\% sparsity; \method{} uses LogN scaling; parentheses give the change
  from dense $\pack{}_{\mathrm{JL}}$.}
  \label{tab:llama}
  \centering
  \scriptsize
  \setlength{\aboverulesep}{0pt}
  \setlength{\belowrulesep}{0pt}
  \renewcommand{\arraystretch}{1.15}
  \setlength{\tabcolsep}{2.5pt}
  \begin{tabularx}{\textwidth}{@{}l|*{4}{>{\hsize=.75\hsize}Y}>{\hsize=2.0\hsize}Y
      |*{4}{>{\hsize=.75\hsize}Y}>{\hsize=2.0\hsize}Y@{}}
    \toprule
    & \multicolumn{5}{c|}{\textbf{32K}} & \multicolumn{5}{c}{\textbf{64K}}\\
    Method & MK2 & VT & FWE & QA1 & Avg\nodelta & MK2 & VT & FWE & QA1 & Avg\nodelta\\
    \midrule
    InfLLM~\citep{xiao2024infllm}
      & 10.00 & 34.00 & 50.00 & 22.00 & 29.00\nodelta
      & \phantom{0}4.00 & 18.00 & 66.67 & \phantom{0}8.00 & 24.17\nodelta\\
    ReAttention~\citep{liu2025reattention}
      & 14.00 & 44.00 & \textbf{82.67} & 20.00 & 40.17\nodelta
      & \phantom{0}2.00 & 42.00 & \textbf{86.67} & 14.00 & 36.17\nodelta\\
    \midrule
    $\pack{}_{\mathrm{JL}}$~\citep{tang2026jetlong}
      & \textbf{56.00} & 55.20 & 57.33 & \textbf{56.00} & 56.13\nodelta
      & 22.00 & 38.80 & 46.67 & 56.00 & 40.87\nodelta\\
    \quad$\pick{}_{\mathrm{BL}}\circ\pack{}_{\mathrm{JL}}$\,+\,LogN
      & \textbf{56.00} & \textbf{86.00} & 73.33 & 44.00 & \textbf{64.83}\,($+$8.70)
      & \textbf{52.00} & \textbf{83.20} & 56.00 & \textbf{72.00} & \textbf{65.80}\,($+$24.93)\\
    \bottomrule
  \end{tabularx}
\end{table}

\subsection{Higher sparsity is faster without hurting perplexity}
\label{sec:exp-sparsity}

TTo see how speed and quality change with sparsity, we vary the \pick{}
threshold under $\pack{}_{\mathrm{JL}}$ (Table~\ref{tab:scaling}). On Qwen3.5-4B, the speedup
over dense attention grows with sparsity: at 512K it rises from
1.00$\times$ at low sparsity (8--13\%) to 1.15$\times$ at high sparsity (50--69\%),
and at high sparsity it rises from 1.15$\times$ at 512K to 1.20$\times$ at 2M.
On the post-trained Qwen3-8B at 128K, with LogN scaling, \method{} has lower perplexity
than dense attention at every sparsity we test, from 11.021 dense to 10.938 at 21\% and
10.971 at 80\%. Higher sparsity thus makes prefill faster without hurting perplexity.

\begin{table}[H]
  \caption{\textbf{\method{} is faster at higher sparsity without hurting perplexity.}
  \textbf{(a)} Prefill speedup of \method{} on Qwen3.5-4B over dense attention (the same
  kernel at near-zero sparsity) under $\pack{}_{\mathrm{JL}}$ at three thresholds; the observed
  sparsity rises with length, so each row gives a range. \textbf{(b)} PG19 perplexity of the
  post-trained Qwen3-8B at 128K under $\pack{}_{\mathrm{JL}}$; \method{} uses LogN (+\,LogN).}
  \label{tab:scaling}
  \centering
  \footnotesize
  \renewcommand{\arraystretch}{1.1}
  \begin{minipage}[c]{0.45\textwidth}
    \centering
    \begin{tabular}{@{}l ccc@{}}
      sparsity & 512K & 1M & 2M\\
      \midrule
      \textcolor{gray}{dense} & \textcolor{gray}{51.0\,s} & \textcolor{gray}{177.8\,s}
        & \textcolor{gray}{636.6\,s}\\
      low (8--13\%)  & 1.00$\times$ & 1.01$\times$ & 0.99$\times$\\
      mid (26--36\%) & 1.04$\times$ & 1.07$\times$ & 1.06$\times$\\
      high (50--69\%) & \textbf{1.15$\times$} & \textbf{1.19$\times$} & \textbf{1.20$\times$}\\
    \end{tabular}
  \end{minipage}\hfill
  \begin{minipage}[c]{0.53\textwidth}
    \centering
    \setlength{\tabcolsep}{3.5pt}
    \begin{tabular}{@{}l ccccc@{}}
      sparsity & dense & 20\% & 40\% & 60\% & 80\%\\
      \midrule
      PG19 ppl $\downarrow$ & 11.021 & \textbf{10.938} & 10.944 & 11.012 & 10.971\\
    \end{tabular}
  \end{minipage}
  \par\vspace{3pt}
  \begin{minipage}[t]{0.45\textwidth}
    \centering
    \parbox[t]{\linewidth}{\raggedright (a) \textbf{Speedup}. Reaches 1.20$\times$ at 2M tokens.}
  \end{minipage}\hfill
  \begin{minipage}[t]{0.53\textwidth}
    \centering
    \parbox[t]{\linewidth}{\raggedright (b) \textbf{Perplexity}. Below dense at every sparsity.}
  \end{minipage}
\end{table}

\begin{table}[H]
  \caption{\textbf{On the post-trained Qwen3-8B, \method{} is more accurate than dense
  attention up to 60\% sparsity, where it runs 1.16--1.25$\times$ faster.} Per-task
  RULER-13 under $\pack{}_{\mathrm{JL}}$ at 64K and 128K; \method{} uses LogN scaling;
  parentheses give the change in average from dense; speedups are end-to-end prefill. S = single needle, MK = multi-key,
  MV/MQ = multi-value/multi-query, VT = variable tracking, CWE/FWE = common/frequent word
  extraction, QA = question answering.}
  \label{tab:instruct}
  \centering
  \scriptsize
  \renewcommand{\arraystretch}{1.1}
  \setlength{\tabcolsep}{2.5pt}
  \setlength{\aboverulesep}{0pt}
  \setlength{\belowrulesep}{0pt}
  \begin{tabularx}{\textwidth}{@{}l l|*{13}{>{\hsize=.87\hsize}Y}>{\hsize=2.29\hsize}Y>{\hsize=1.4\hsize}Y@{}}
    \toprule
    $L$ & Sparsity & S1 & S2 & S3 & MK1 & MK2 & MK3 & MV & MQ & VT & CWE & FWE & QA1 & QA2 & Avg & Speedup\\
    \midrule
    64K & 0\% (dense) & 100 & 100 & 100 & 98 & \textbf{96} & \textbf{96} & \textbf{99.0} & 99.0 & \textbf{100.0} & 65.2 & \textbf{85.3} & 52 & \textbf{52} & 87.89\nodelta & \\
        & 20\% & 100 & 100 & 100 & 98 & \textbf{96} & \textbf{96} & 98.5 & 99.0 & \textbf{100.0} & \textbf{67.6} & 83.3 & \textbf{64} & 50 & \textbf{88.65}\,($+$0.76) & 1.06$\times$\\
        & 40\% & 100 & 100 & 100 & 98 & \textbf{96} & \textbf{96} & 98.5 & 99.0 & \textbf{100.0} & 64.2 & 82.7 & \textbf{64} & \textbf{52} & 88.49\,($+$0.60) & 1.10$\times$\\
        & 60\% & 100 & 100 & 100 & 98 & 94 & 92 & 98.5 & \textbf{99.5} & \textbf{100.0} & 65.6 & 83.3 & 62 & \textbf{52} & 88.07\,($+$0.18) & 1.16$\times$\\
        & 80\% & 100 & 100 & 100 & \textbf{100} & \textbf{96} & 86 & 98.0 & 98.5 & 99.2 & 64.8 & 82.7 & 60 & 48 & 87.17\,($-$0.72) & \textbf{1.22$\times$}\\
    \midrule
    128K & 0\% (dense) & 100 & 100 & 100 & 98 & 82 & 56 & \textbf{97.5} & 97.5 & \textbf{100.0} & 32.8 & 79.3 & 48 & 38 & 79.16\nodelta & \\
         & 20\% & 100 & 100 & 100 & \textbf{100} & 76 & 70 & 97.0 & \textbf{98.5} & 99.2 & \textbf{41.4} & \textbf{81.3} & 60 & \textbf{46} & 82.26\,($+$3.10) & 1.08$\times$\\
         & 40\% & 100 & 100 & 100 & \textbf{100} & 80 & 76 & 96.5 & \textbf{98.5} & 99.6 & 40.0 & \textbf{81.3} & 54 & 44 & 82.30\,($+$3.14) & 1.16$\times$\\
         & 60\% & 100 & 100 & 100 & \textbf{100} & \textbf{86} & \textbf{80} & \textbf{97.5} & 98.0 & \textbf{100.0} & 36.4 & 78.7 & 60 & 44 & \textbf{83.12}\,($+$3.96) & 1.25$\times$\\
         & 80\% & 100 & 100 & 100 & \textbf{100} & 84 & 54 & 97.0 & 98.0 & 98.0 & 34.8 & 78.7 & \textbf{62} & 44 & 80.81\,($+$1.65) & \textbf{1.34$\times$}\\
    \bottomrule
  \end{tabularx}
\end{table}

Table~\ref{tab:instruct} repeats the sweep on the post-trained Qwen3-8B with LogN
scaling, across the thirteen RULER tasks at 64K and 128K. \method{} is more accurate than dense attention up to 60\%
sparsity at 64K and at every sparsity at 128K, by up to 0.76 and 3.96 points, and at
60\% sparsity it runs 1.16$\times$ faster at 64K and 1.25$\times$ faster at 128K. At
80\% sparsity it runs 1.22--1.34$\times$ faster and stays within 0.72 points of dense
attention at 64K. Sparsity up to 60\% therefore adds speed at no cost in accuracy.

\method{} also speeds up decoding. On Qwen3-8B base, with requests that generate 8K
tokens, \pick{} skips 66\% of the tiles during decoding and runs decoding
1.05--1.19$\times$ faster than dense attention under the same map, from 128K to one
million tokens (Table~\ref{tab:decode}). Together with the faster prefill, a full
request is 1.07--1.22$\times$ faster.

\begin{table}[H]
  \caption{\textbf{\method{} speeds up both prefill and decoding.} Time (s) for one
  request on Qwen3-8B base that generates 8K tokens, under $\pack{}_{\mathrm{JL}}$ with LogN
  scaling, with dense attention and with \method{} (H200; two GPUs at 1M); speedups are
  over dense attention under the same map.}
  \label{tab:decode}
  \centering
  \footnotesize
  \setlength{\aboverulesep}{0pt}
  \setlength{\belowrulesep}{0pt}
  \renewcommand{\arraystretch}{1.1}
  \setlength{\tabcolsep}{4pt}
  \begin{tabular*}{\textwidth}{@{\extracolsep{\fill}}l|ccc|ccc|ccc@{}}
    \toprule
    & \multicolumn{3}{c|}{\textbf{Prefill}} & \multicolumn{3}{c|}{\textbf{Decode}}
      & \multicolumn{3}{c}{\textbf{Total}}\\
    $L$ & Dense & \method{} & Speedup & Dense & \method{} & Speedup & Dense & \method{} & Speedup\\
    \midrule
    128K & 15.2  & 12.5  & 1.21$\times$ & 98.3  & 93.6  & 1.05$\times$ & 113.5  & 106.2 & 1.07$\times$\\
    256K & 54.4  & 43.2  & 1.26$\times$ & 134.4 & 122.0 & 1.10$\times$ & 188.8  & 165.2 & 1.14$\times$\\
    512K & 197.1 & 158.4 & 1.24$\times$ & 217.2 & 182.4 & 1.19$\times$ & 414.3  & 340.8 & 1.22$\times$\\
    1M   & 759.9 & 609.0 & 1.25$\times$ & 357.2 & 304.8 & 1.17$\times$ & 1117.1 & 913.7 & 1.22$\times$\\
    \bottomrule
  \end{tabular*}
\end{table}

\subsection{Sparsity reduces the extension error}
\label{sec:exp-error}

We test the hypothesis of Section~\ref{sec:motivation} with the in-window
simulation. On Qwen3-8B base ($W=32$K), we apply $\pack{}_{\mathrm{JL}}$ built for an
apparent window of 16K or 8K ($G=2$ or 4) to 32K-token inputs, with dense attention
and with \pick{} at 50\% sparsity (Table~\ref{tab:sim-error}). \pick{} lowers the
relative error of the attention output from 0.156 to 0.122 at $G=2$ and from 0.241
to 0.216 at $G=4$, by 21\% and 11\%. Sparsity brings the extended attention
closer to what the model computes inside its trained window.

\begin{table}[H]
  \caption{\textbf{\pick{} lowers the simulated extension error of
  $\pack{}_{\mathrm{JL}}$.} Relative error of the attention output
  (lower is better) for $\pack{}_{\mathrm{JL}}$ simulating a $G\times$ extension,
  dense and with \pick{} at 50\% sparsity.}
  \label{tab:sim-error}
  \centering
  \footnotesize
  \renewcommand{\arraystretch}{1.15}
  \begin{tabular}{@{}cc|cc@{}}
    \toprule
    $\tilde{W}$ & $G$ & $\pack{}_{\mathrm{JL}}$ & $\pick{}_{\mathrm{BL}}\circ\pack{}_{\mathrm{JL}}$\\
    \midrule
    16K & 2 & 0.156 & \textbf{0.122}\\
    8K  & 4 & 0.241 & \textbf{0.216}\\
    \bottomrule
  \end{tabular}
\end{table}
\section{Conclusion}
\label{sec:conclusion}

We introduce \method{}, which performs repositioning and sparse attention in a
single forward pass: \textsc{Pack} places every key inside the trained window
with a training-free position map, and \textsc{Pick} computes only the remote
blocks whose scores under that map come close to the running maximum. On seven
of eight Qwen3 model sizes and context lengths, \method{} is more accurate than
dense attention under the same map while being up to 1.2$\times$ faster. Against
the recipes that released Qwen2.5, Qwen3.5, and Qwen3.8 models ship with, it is
1.0--11.0 points more accurate and up to 1.2$\times$ faster from 128K to one million
tokens, and 11.6 points more accurate at four million tokens, 16$\times$ the
trained window of Qwen3.5-9B. Sparse attention thus serves both length
generalization and inference cost. Assigning positions to the blocks that \pick{}
keeps, rather than fixing them in advance with the \pack{} map, is a next step.

\paragraph{Limitations.} We fit the threshold $\lambda$ for each task and
length on the evaluation prompts; the fit uses no labels, but the fitted threshold
varies across tasks (Table~\ref{tab:blasst-calibration}), so a single threshold
per model would not hold the same sparsity everywhere. In hybrid models,
\method{} sparsifies only the softmax attention layers. Most of our results use
one sparsity level, about 50\%, and Section~\ref{sec:exp-sparsity} varies it from 8\%
to 82\%.

\clearpage
\bibliography{references}

\begin{thebibliography}{63}
\providecommand{\natexlab}[1]{#1}
\providecommand{\url}[1]{\texttt{#1}}
\expandafter\ifx\csname urlstyle\endcsname\relax
  \providecommand{\doi}[1]{doi: #1}\else
  \providecommand{\doi}{doi: \begingroup \urlstyle{rm}\Url}\fi

\bibitem[An et~al.(2024)An, Huang, Zhang, Gong, Qiu, Zhou, and Kong]{an2024dca}
Chenxin An, Fei Huang, Jun Zhang, Shansan Gong, Xipeng Qiu, Chang Zhou, and Lingpeng Kong.
\newblock Training-free long-context scaling of large language models.
\newblock In \emph{Proceedings of the 41st International Conference on Machine Learning}, volume 235 of \emph{Proceedings of Machine Learning Research}, pp.\  1493--1510. PMLR, 2024.
\newblock URL \url{https://proceedings.mlr.press/v235/an24b.html}.

\bibitem[Bai et~al.(2023)Bai, Bai, Chu, Cui, Dang, Deng, Fan, Ge, Han, Huang, et~al.]{bai2023qwen}
Jinze Bai, Shuai Bai, Yunfei Chu, Zeyu Cui, Kai Dang, Xiaodong Deng, Yang Fan, Wenbin Ge, Yu~Han, Fei Huang, et~al.
\newblock Qwen technical report.
\newblock \emph{arXiv preprint arXiv:2309.16609}, 2023.
\newblock URL \url{https://arxiv.org/abs/2309.16609}.

\bibitem[Beltagy et~al.(2020)Beltagy, Peters, and Cohan]{beltagy2020longformer}
Iz~Beltagy, Matthew~E. Peters, and Arman Cohan.
\newblock Longformer: The long-document transformer.
\newblock \emph{arXiv preprint arXiv:2004.05150}, 2020.
\newblock URL \url{https://arxiv.org/abs/2004.05150}.

\bibitem[bloc97(2023)]{bloc97ntk2023}
bloc97.
\newblock {NTK-Aware} scaled {RoPE} allows {LLaMA} models to have extended (8k+) context size without any fine-tuning and minimal perplexity degradation.
\newblock Reddit r/LocalLLaMA, 2023.
\newblock URL \url{https://www.reddit.com/r/LocalLLaMA/comments/14lz7j5/ntkaware_scaled_rope_allows_llama_models_to_have/}.

\bibitem[Chen et~al.(2023)Chen, Wong, Chen, and Tian]{chen2023position}
Shouyuan Chen, Sherman Wong, Liangjian Chen, and Yuandong Tian.
\newblock Extending context window of large language models via positional interpolation.
\newblock \emph{arXiv preprint arXiv:2306.15595}, 2023.
\newblock URL \url{https://arxiv.org/abs/2306.15595}.

\bibitem[Chen et~al.(2024)Chen, Qian, Tang, Lai, Liu, Han, and Jia]{chen2024longlora}
Yukang Chen, Shengju Qian, Haotian Tang, Xin Lai, Zhijian Liu, Song Han, and Jiaya Jia.
\newblock {LongLoRA}: Efficient fine-tuning of long-context large language models.
\newblock In \emph{The Twelfth International Conference on Learning Representations}, 2024.
\newblock URL \url{https://arxiv.org/abs/2309.12307}.

\bibitem[Child et~al.(2019)Child, Gray, Radford, and Sutskever]{child2019sparse}
Rewon Child, Scott Gray, Alec Radford, and Ilya Sutskever.
\newblock Generating long sequences with sparse transformers.
\newblock \emph{arXiv preprint arXiv:1904.10509}, 2019.
\newblock URL \url{https://arxiv.org/abs/1904.10509}.

\bibitem[Dang et~al.(2025)Dang, Thoppay, Yang, Wang, Chaudhary, and Han]{dang2025self}
Phat~Thanh Dang, Saahil Thoppay, Wang Yang, Qifan Wang, Vipin Chaudhary, and Xiaotian Han.
\newblock {SELF}: Self-extend the context length with logistic growth function.
\newblock \emph{arXiv preprint arXiv:2505.17296}, 2025.
\newblock URL \url{https://arxiv.org/abs/2505.17296}.

\bibitem[Dao et~al.(2022)Dao, Fu, Ermon, Rudra, and R{\'e}]{dao2022flashattention}
Tri Dao, Daniel~Y. Fu, Stefano Ermon, Atri Rudra, and Christopher R{\'e}.
\newblock {FlashAttention}: Fast and memory-efficient exact attention with {IO}-awareness.
\newblock In \emph{Advances in Neural Information Processing Systems}, volume~35, pp.\  16344--16359, 2022.
\newblock URL \url{https://arxiv.org/abs/2205.14135}.

\bibitem[{DeepSeek-AI}(2026)]{deepseek2026v4}
{DeepSeek-AI}.
\newblock {DeepSeek-V4}: Towards highly efficient million-token context intelligence.
\newblock \emph{arXiv preprint arXiv:2606.19348}, 2026.
\newblock URL \url{https://arxiv.org/abs/2606.19348}.

\bibitem[Ding et~al.(2024)Ding, Zhang, Zhang, Xu, Shang, Xu, Yang, and Yang]{ding2024longrope}
Yiran Ding, Li~Lyna Zhang, Chengruidong Zhang, Yuanyuan Xu, Ning Shang, Jiahang Xu, Fan Yang, and Mao Yang.
\newblock {LongRoPE}: Extending {LLM} context window beyond 2 million tokens.
\newblock In \emph{Proceedings of the 41st International Conference on Machine Learning}, volume 235 of \emph{Proceedings of Machine Learning Research}, pp.\  11091--11104. PMLR, 2024.
\newblock URL \url{https://proceedings.mlr.press/v235/ding24i.html}.

\bibitem[Dubey et~al.(2024)Dubey, Jauhri, Pandey, Kadian, et~al.]{dubey2024llama3}
Abhimanyu Dubey, Abhinav Jauhri, Abhinav Pandey, Abhishek Kadian, et~al.
\newblock The {Llama} 3 herd of models.
\newblock \emph{arXiv preprint arXiv:2407.21783}, 2024.
\newblock URL \url{https://arxiv.org/abs/2407.21783}.

\bibitem[emozilla(2023)]{emozilla2023dynamic}
emozilla.
\newblock Dynamically scaled {RoPE} further increases performance of long context {LLaMA} with zero fine-tuning.
\newblock Reddit r/LocalLLaMA, 2023.
\newblock URL \url{https://www.reddit.com/r/LocalLLaMA/comments/14mrgpr/dynamically_scaled_rope_further_increases/}.

\bibitem[Fu et~al.(2024)Fu, Panda, Niu, Yue, Hajishirzi, Kim, and Peng]{fu2024data}
Yao Fu, Rameswar Panda, Xinyao Niu, Xiang Yue, Hannaneh Hajishirzi, Yoon Kim, and Hao Peng.
\newblock Data engineering for scaling language models to 128{K} context.
\newblock In \emph{Proceedings of the 41st International Conference on Machine Learning}, 2024.
\newblock URL \url{https://arxiv.org/abs/2402.10171}.

\bibitem[Golowich et~al.(2025)Golowich, Jelassi, Brandfonbrener, Kakade, and Malach]{golowich2025sparsity}
Noah Golowich, Samy Jelassi, David Brandfonbrener, Sham~M. Kakade, and Eran Malach.
\newblock The role of sparsity for length generalization in transformers.
\newblock \emph{arXiv preprint arXiv:2502.16792}, 2025.
\newblock URL \url{https://arxiv.org/abs/2502.16792}.

\bibitem[Gu \& Dao(2024)Gu and Dao]{gu2023mamba}
Albert Gu and Tri Dao.
\newblock Mamba: Linear-time sequence modeling with selective state spaces.
\newblock In \emph{First Conference on Language Modeling}, 2024.
\newblock URL \url{https://arxiv.org/abs/2312.00752}.

\bibitem[Han et~al.(2024)Han, Wang, Peng, Xiong, Chen, Ji, and Wang]{han2024lminfinite}
Chi Han, Qifan Wang, Hao Peng, Wenhan Xiong, Yu~Chen, Heng Ji, and Sinong Wang.
\newblock {LM-Infinite}: Zero-shot extreme length generalization for large language models.
\newblock In \emph{Proceedings of the 2024 Conference of the North American Chapter of the Association for Computational Linguistics}, 2024.
\newblock URL \url{https://arxiv.org/abs/2308.16137}.

\bibitem[Hsieh et~al.(2024)Hsieh, Sun, Kriman, Acharya, Rekesh, Jia, Zhang, and Ginsburg]{hsieh2024ruler}
Cheng-Ping Hsieh, Simeng Sun, Samuel Kriman, Shantanu Acharya, Dima Rekesh, Fei Jia, Yang Zhang, and Boris Ginsburg.
\newblock {RULER}: What's the real context size of your long-context language models?
\newblock In \emph{Conference on Language Modeling}, 2024.
\newblock URL \url{https://arxiv.org/abs/2404.06654}.

\bibitem[Jiang et~al.(2024)Jiang, Li, Zhang, Wu, Luo, Ahn, Han, Abdi, Li, Lin, Yang, and Qiu]{jiang2024minference}
Huiqiang Jiang, Yucheng Li, Chengruidong Zhang, Qianhui Wu, Xufang Luo, Surin Ahn, Zhenhua Han, Amir~H. Abdi, Dongsheng Li, Chin-Yew Lin, Yuqing Yang, and Lili Qiu.
\newblock {MInference} 1.0: Accelerating pre-filling for long-context {LLM}s via dynamic sparse attention.
\newblock In \emph{Advances in Neural Information Processing Systems}, 2024.
\newblock URL \url{https://openreview.net/forum?id=fPBACAbqSN}.

\bibitem[Jin et~al.(2024)Jin, Han, Yang, Jiang, Liu, Chang, Chen, and Hu]{jin2024selfextend}
Hongye Jin, Xiaotian Han, Jingfeng Yang, Zhimeng Jiang, Zirui Liu, Chia-Yuan Chang, Huiyuan Chen, and Xia Hu.
\newblock {LLM} maybe {LongLM}: {SelfExtend} {LLM} context window without tuning.
\newblock In \emph{Proceedings of the 41st International Conference on Machine Learning}, volume 235 of \emph{Proceedings of Machine Learning Research}, pp.\  22099--22114. PMLR, 2024.
\newblock URL \url{https://proceedings.mlr.press/v235/jin24b.html}.

\bibitem[Joshi et~al.(2026)Joshi, Dixit, Chowdhury, Shrivastava, Gonzalez, Stoica, Agrawal, and Desai]{joshi2026inference}
Sahil Joshi, Prithvi Dixit, Agniva Chowdhury, Anshumali Shrivastava, Joseph~E. Gonzalez, Ion Stoica, Kumar~Krishna Agrawal, and Aditya Desai.
\newblock Inference time context sparsity: Illusion or opportunity?
\newblock \emph{arXiv preprint arXiv:2605.24168}, 2026.
\newblock URL \url{https://arxiv.org/abs/2605.24168}.

\bibitem[Katharopoulos et~al.(2020)Katharopoulos, Vyas, Pappas, and Fleuret]{katharopoulos2020linear}
Angelos Katharopoulos, Apoorv Vyas, Nikolaos Pappas, and Fran{\c{c}}ois Fleuret.
\newblock Transformers are {RNNs}: Fast autoregressive transformers with linear attention.
\newblock In \emph{Proceedings of the 37th International Conference on Machine Learning}, 2020.
\newblock URL \url{https://arxiv.org/abs/2006.16236}.

\bibitem[Kazemnejad et~al.(2023)Kazemnejad, Padhi, Natesan~Ramamurthy, Das, and Reddy]{kazemnejad2023nope}
Amirhossein Kazemnejad, Inkit Padhi, Karthikeyan Natesan~Ramamurthy, Payel Das, and Siva Reddy.
\newblock The impact of positional encoding on length generalization in transformers.
\newblock In \emph{Advances in Neural Information Processing Systems}, 2023.
\newblock URL \url{https://arxiv.org/abs/2305.19466}.

\bibitem[{Kimi Team}(2026)]{kimi2026k3}
{Kimi Team}.
\newblock {Kimi K3}: Open frontier intelligence, July 2026.
\newblock URL \url{https://github.com/MoonshotAI/Kimi-K3/blob/main/k3_tech_report.pdf}.

\bibitem[Lai et~al.(2025)Lai, Lu, Luo, Ma, and Zhou]{lai2025flexprefill}
Xunhao Lai, Jianqiao Lu, Yao Luo, Yiyuan Ma, and Xun Zhou.
\newblock {FlexPrefill}: A context-aware sparse attention mechanism for efficient long-sequence inference.
\newblock In \emph{The Thirteenth International Conference on Learning Representations}, 2025.
\newblock URL \url{https://openreview.net/forum?id=OfjIlbelrT}.

\bibitem[Lee et~al.(2025{\natexlab{a}})Lee, Park, Suh, and Hwang]{lee2025infinitehip}
Heejun Lee, Geon Park, Jaduk Suh, and Sung~Ju Hwang.
\newblock {InfiniteHiP}: Extending language model context up to 3 million tokens on a single {GPU}.
\newblock \emph{arXiv preprint arXiv:2502.08910}, 2025{\natexlab{a}}.
\newblock URL \url{https://arxiv.org/abs/2502.08910}.

\bibitem[Lee et~al.(2025{\natexlab{b}})Lee, Chen, Dai, et~al.]{lee2024loft}
Jinhyuk Lee, Anthony Chen, Zhuyun Dai, et~al.
\newblock Can long-context language models subsume retrieval, {RAG}, {SQL}, and more?
\newblock In \emph{The Thirteenth International Conference on Learning Representations}, 2025{\natexlab{b}}.
\newblock URL \url{https://arxiv.org/abs/2406.13121}.

\bibitem[Li et~al.(2025)Li, Zhang, Li, and Han]{li2025gali}
Yan Li, Tianyi Zhang, Zechuan Li, and Caren Han.
\newblock A training-free length extrapolation approach for {LLMs}: Greedy attention logit interpolation.
\newblock In \emph{Proceedings of the 2025 Conference on Empirical Methods in Natural Language Processing}, pp.\  8773--8793, 2025.
\newblock URL \url{https://arxiv.org/abs/2502.02659}.

\bibitem[Li et~al.(2024)Li, Huang, Yang, et~al.]{li2024snapkv}
Yuhong Li, Yingbing Huang, Bowen Yang, et~al.
\newblock {SnapKV}: {LLM} knows what you are looking for before generation.
\newblock In \emph{Advances in Neural Information Processing Systems}, 2024.
\newblock URL \url{https://arxiv.org/abs/2404.14469}.

\bibitem[Liu et~al.(2025)Liu, Li, Guo, Liu, Song, Lv, Yan, Li, Liu, and Qiu]{liu2025reattention}
Xiaoran Liu, Ruixiao Li, Qipeng Guo, Zhigeng Liu, Yuerong Song, Kai Lv, Hang Yan, Linlin Li, Qun Liu, and Xipeng Qiu.
\newblock {ReAttention}: Training-free infinite context with finite attention scope.
\newblock In \emph{The Thirteenth International Conference on Learning Representations}, 2025.
\newblock URL \url{https://arxiv.org/abs/2407.15176}.

\bibitem[Lu et~al.(2025)Lu, Jiang, Liu, et~al.]{lu2025moba}
Enzhe Lu, Zhejun Jiang, Jingyuan Liu, et~al.
\newblock {MoBA}: Mixture of block attention for long-context {LLMs}.
\newblock In \emph{Advances in Neural Information Processing Systems}, 2025.
\newblock URL \url{https://arxiv.org/abs/2502.13189}.

\bibitem[Lu et~al.(2024)Lu, Zhou, He, Zhao, Ji, Gui, Zhang, and Huang]{lu2024longheads}
Yi~Lu, Xin Zhou, Wei He, Jun Zhao, Tao Ji, Tao Gui, Qi~Zhang, and Xuanjing Huang.
\newblock {LongHeads}: Multi-head attention is secretly a long context processor.
\newblock In \emph{Findings of the Association for Computational Linguistics: EMNLP 2024}, pp.\  7136--7148, 2024.
\newblock URL \url{https://arxiv.org/abs/2402.10685}.

\bibitem[Nakanishi(2025)]{nakanishi2025ssmax}
Ken~M. Nakanishi.
\newblock Scalable-softmax is superior for attention.
\newblock \emph{arXiv preprint arXiv:2501.19399}, 2025.
\newblock URL \url{https://arxiv.org/abs/2501.19399}.

\bibitem[Peng et~al.(2024)Peng, Quesnelle, Fan, and Shippole]{peng2024yarn}
Bowen Peng, Jeffrey Quesnelle, Honglu Fan, and Enrico Shippole.
\newblock {YaRN}: Efficient context window extension of large language models.
\newblock In \emph{The Twelfth International Conference on Learning Representations}, 2024.
\newblock URL \url{https://openreview.net/forum?id=wHBfxhZu1u}.

\bibitem[Press et~al.(2022)Press, Smith, and Lewis]{press2022alibi}
Ofir Press, Noah~A. Smith, and Mike Lewis.
\newblock Train short, test long: Attention with linear biases enables input length extrapolation.
\newblock In \emph{International Conference on Learning Representations}, 2022.
\newblock URL \url{https://arxiv.org/abs/2108.12409}.

\bibitem[{Qwen Team}(2024)]{qwen2024qwen25}
{Qwen Team}.
\newblock {Qwen2.5} technical report.
\newblock \emph{arXiv preprint arXiv:2412.15115}, 2024.
\newblock URL \url{https://arxiv.org/abs/2412.15115}.

\bibitem[{Qwen Team}(2025{\natexlab{a}})]{qwen2025qwen25m}
{Qwen Team}.
\newblock {Qwen2.5-1M} technical report.
\newblock \emph{arXiv preprint arXiv:2501.15383}, 2025{\natexlab{a}}.
\newblock URL \url{https://arxiv.org/abs/2501.15383}.

\bibitem[{Qwen Team}(2025{\natexlab{b}})]{qwen2025qwen3}
{Qwen Team}.
\newblock {Qwen3} technical report.
\newblock \emph{arXiv preprint arXiv:2505.09388}, 2025{\natexlab{b}}.
\newblock URL \url{https://arxiv.org/abs/2505.09388}.

\bibitem[{Qwen Team}(2026{\natexlab{a}})]{qwen2026qwen35}
{Qwen Team}.
\newblock {Qwen3.5}: Towards native multimodal agents, February 2026{\natexlab{a}}.
\newblock URL \url{https://qwen.ai/blog?id=qwen3.5}.

\bibitem[{Qwen Team}(2026{\natexlab{b}})]{qwen2026qwen38}
{Qwen Team}.
\newblock {Qwen3.8-Max}: A new bar for coding and cowork, August 2026{\natexlab{b}}.
\newblock URL \url{https://qwen.ai/blog?id=qwen3.8}.

\bibitem[Rae et~al.(2019)Rae, Potapenko, Jayakumar, and Lillicrap]{rae2019compressive}
Jack~W. Rae, Anna Potapenko, Siddhant~M. Jayakumar, and Timothy~P. Lillicrap.
\newblock Compressive transformers for long-range sequence modelling.
\newblock \emph{arXiv preprint arXiv:1911.05507}, 2019.
\newblock URL \url{https://arxiv.org/abs/1911.05507}.

\bibitem[Rando et~al.(2025)Rando, Romani, Sampieri, Franco, Yang, Kyuragi, Galasso, and Hashimoto]{rando2025longcodebench}
Stefano Rando, Luca Romani, Alessio Sampieri, Luca Franco, John Yang, Yuta Kyuragi, Fabio Galasso, and Tatsunori Hashimoto.
\newblock {LongCodeBench}: Evaluating coding {LLMs} at {1M} context windows.
\newblock In \emph{Second Conference on Language Modeling}, 2025.
\newblock URL \url{https://arxiv.org/abs/2505.07897}.

\bibitem[Su(2023)]{su2023rerope}
Jianlin Su.
\newblock Rectified rotary position embeddings.
\newblock \url{https://github.com/bojone/rerope}, 2023.
\newblock Blog post: \url{https://kexue.fm/archives/9708}.

\bibitem[Su et~al.(2021)Su, Lu, Pan, Murtadha, Wen, and Liu]{su2021roformer}
Jianlin Su, Yu~Lu, Shengfeng Pan, Ahmed Murtadha, Bo~Wen, and Yunfeng Liu.
\newblock {RoFormer}: Enhanced transformer with rotary position embedding.
\newblock \emph{arXiv preprint arXiv:2104.09864}, 2021.
\newblock URL \url{https://arxiv.org/abs/2104.09864}.

\bibitem[Tang et~al.(2026)Tang, Wang, Gu, Han, and Cai]{tang2026jetlong}
Haozhan Tang, Zerui Wang, Yuxian Gu, Song Han, and Han Cai.
\newblock {Jet-Long}: Efficient long-context extension with dynamic bifocal {RoPE}.
\newblock \emph{arXiv preprint arXiv:2607.07740}, 2026.
\newblock URL \url{https://arxiv.org/abs/2607.07740}.

\bibitem[Tang et~al.(2024)Tang, Zhao, Zhu, Xiao, Kasikci, and Han]{tang2024quest}
Jiaming Tang, Yilong Zhao, Kan Zhu, Guangxuan Xiao, Baris Kasikci, and Song Han.
\newblock {Quest}: Query-aware sparsity for efficient long-context {LLM} inference.
\newblock In \emph{Proceedings of the 41st International Conference on Machine Learning}, 2024.
\newblock URL \url{https://arxiv.org/abs/2406.10774}.

\bibitem[Tian et~al.(2026)Tian, Zhu, Liu, Wang, and Wang]{tian2026mrrope}
Qingyuan Tian, Wenhong Zhu, Xiaoran Liu, Xiaofeng Wang, and Rui Wang.
\newblock {MrRoPE}: Mixed-radix rotary position embedding.
\newblock In \emph{The Fourteenth International Conference on Learning Representations}, 2026.
\newblock URL \url{https://arxiv.org/abs/2601.22181}.

\bibitem[Vasylenko et~al.(2026)Vasylenko, Pitorro, Martins, and Treviso]{vasylenko2026longcontext}
Pavlo Vasylenko, Hugo Pitorro, Andr{\'e} F.~T. Martins, and Marcos Treviso.
\newblock Long-context generalization with sparse attention.
\newblock In \emph{The Fourteenth International Conference on Learning Representations}, 2026.
\newblock URL \url{https://arxiv.org/abs/2506.16640}.

\bibitem[Xiao et~al.(2024{\natexlab{a}})Xiao, Zhang, Han, Xiao, Lin, Zhang, Liu, and Sun]{xiao2024infllm}
Chaojun Xiao, Pengle Zhang, Xu~Han, Guangxuan Xiao, Yankai Lin, Zhengyan Zhang, Zhiyuan Liu, and Maosong Sun.
\newblock {InfLLM}: Training-free long-context extrapolation for {LLMs} with an efficient context memory.
\newblock In \emph{Advances in Neural Information Processing Systems}, volume~37, 2024{\natexlab{a}}.
\newblock URL \url{https://arxiv.org/abs/2402.04617}.

\bibitem[Xiao et~al.(2024{\natexlab{b}})Xiao, Tian, Chen, Han, and Lewis]{xiao2024streamingllm}
Guangxuan Xiao, Yuandong Tian, Beidi Chen, Song Han, and Mike Lewis.
\newblock Efficient streaming language models with attention sinks.
\newblock In \emph{The Twelfth International Conference on Learning Representations}, 2024{\natexlab{b}}.
\newblock URL \url{https://openreview.net/forum?id=NG7sS51zVF}.

\bibitem[Xiao et~al.(2025)Xiao, Tang, Zuo, Guo, Yang, Tang, Fu, and Han]{xiao2025duoattention}
Guangxuan Xiao, Jiaming Tang, Jingwei Zuo, Junxian Guo, Shang Yang, Haotian Tang, Yao Fu, and Song Han.
\newblock {DuoAttention}: Efficient long-context {LLM} inference with retrieval and streaming heads.
\newblock In \emph{The Thirteenth International Conference on Learning Representations}, 2025.
\newblock URL \url{https://arxiv.org/abs/2410.10819}.

\bibitem[Xiong et~al.(2024)Xiong, Liu, Molybog, et~al.]{xiong2024effective}
Wenhan Xiong, Jingyu Liu, Igor Molybog, et~al.
\newblock Effective long-context scaling of foundation models.
\newblock In \emph{Proceedings of the 2024 Conference of the North American Chapter of the Association for Computational Linguistics}, 2024.
\newblock URL \url{https://arxiv.org/abs/2309.16039}.

\bibitem[Xu et~al.(2025{\natexlab{a}})Xu, Xiao, Huang, Guo, and Han]{xu2025xattention}
Ruyi Xu, Guangxuan Xiao, Haofeng Huang, Junxian Guo, and Song Han.
\newblock {XAttention}: Block sparse attention with antidiagonal scoring.
\newblock In \emph{Proceedings of the 42nd International Conference on Machine Learning}, volume 267 of \emph{Proceedings of Machine Learning Research}, pp.\  69819--69831. PMLR, 2025{\natexlab{a}}.
\newblock URL \url{https://proceedings.mlr.press/v267/xu25ag.html}.

\bibitem[Xu et~al.(2025{\natexlab{b}})Xu, Li, Chen, Lin, Han, and Ding]{xu2025adagrope}
Xinhao Xu, Jiaxin Li, Hui Chen, Zijia Lin, Jungong Han, and Guiguang Ding.
\newblock Extending {LLM} context window with adaptive grouped positional encoding: A training-free method.
\newblock In \emph{Proceedings of the 63rd Annual Meeting of the Association for Computational Linguistics (Volume 1: Long Papers)}, pp.\  573--587, 2025{\natexlab{b}}.
\newblock URL \url{https://aclanthology.org/2025.acl-long.28/}.

\bibitem[Yao et~al.(2023)Yao, Zhao, Yu, Du, Shafran, Narasimhan, and Cao]{yao2023react}
Shunyu Yao, Jeffrey Zhao, Dian Yu, Nan Du, Izhak Shafran, Karthik Narasimhan, and Yuan Cao.
\newblock {ReAct}: Synergizing reasoning and acting in language models.
\newblock In \emph{The Eleventh International Conference on Learning Representations}, 2023.
\newblock URL \url{https://arxiv.org/abs/2210.03629}.

\bibitem[Yuan et~al.(2026)Yuan, Shinn, Xu, Cui, Klimiashvili, Xiao, Zheng, Li, Zhou, Ye, You, Zheng, Brown, Wang, Hoehnerbach, Cai, Demouth, Owens, Hu, Han, Liu, and Mao]{yuan2026blasst}
Jiayi Yuan, Cameron Shinn, Kai Xu, Jingze Cui, George Klimiashvili, Guangxuan Xiao, Perkz Zheng, Bo~Li, Yuxin Zhou, Zhouhai Ye, Weijie You, Tian Zheng, Dominic Brown, Pengbo Wang, Markus Hoehnerbach, Richard Cai, Julien Demouth, John~D. Owens, Xia Hu, Song Han, Timmy Liu, and Huizi Mao.
\newblock {BLASST}: Dynamic blocked attention sparsity via softmax thresholding.
\newblock In \emph{Proceedings of Machine Learning and Systems}, volume~8, 2026.
\newblock URL \url{https://arxiv.org/abs/2512.12087}.

\bibitem[Yuan et~al.(2025)Yuan, Gao, Dai, et~al.]{yuan2025nsa}
Jingyang Yuan, Huazuo Gao, Damai Dai, et~al.
\newblock Native sparse attention: Hardware-aligned and natively trainable sparse attention.
\newblock In \emph{Proceedings of the 63rd Annual Meeting of the Association for Computational Linguistics (Volume 1: Long Papers)}, pp.\  23078--23097, 2025.
\newblock URL \url{https://arxiv.org/abs/2502.11089}.

\bibitem[Zaheer et~al.(2020)Zaheer, Guruganesh, Dubey, et~al.]{zaheer2020bigbird}
Manzil Zaheer, Guru Guruganesh, Kumar~Avinava Dubey, et~al.
\newblock Big bird: Transformers for longer sequences.
\newblock In \emph{Advances in Neural Information Processing Systems}, volume~33, 2020.
\newblock URL \url{https://arxiv.org/abs/2007.14062}.

\bibitem[{Z.ai}(2026)]{zai2026glm52}
{Z.ai}.
\newblock {GLM-5.2}: Built for long-horizon tasks, June 2026.
\newblock URL \url{https://huggingface.co/blog/zai-org/glm-52-blog}.

\bibitem[Zhang et~al.(2025)Zhang, Xiang, Huang, Wei, Xi, Zhu, and Chen]{zhang2025spargeattn}
Jintao Zhang, Chendong Xiang, Haofeng Huang, Jia Wei, Haocheng Xi, Jun Zhu, and Jianfei Chen.
\newblock {SpargeAttention}: Accurate and training-free sparse attention accelerating any model inference.
\newblock In \emph{Proceedings of the 42nd International Conference on Machine Learning}, 2025.
\newblock URL \url{https://arxiv.org/abs/2502.18137}.

\bibitem[Zhang et~al.(2026)Zhang, Gao, Gan, Yuan, Lin, Peng, Li, and Hu]{zhang2026lampe}
Sikui Zhang, Guangze Gao, Ziyun Gan, Chunfeng Yuan, Zefeng Lin, Houwen Peng, Bing Li, and Weiming Hu.
\newblock {LaMPE}: Length-aware multi-grained positional encoding for adaptive long-context scaling without training.
\newblock In \emph{Findings of the Association for Computational Linguistics: ACL 2026}, 2026.
\newblock URL \url{https://arxiv.org/abs/2508.02308}.

\bibitem[Zhang et~al.(2023)Zhang, Sheng, Zhou, et~al.]{zhang2023h2o}
Zhenyu Zhang, Ying Sheng, Tianyi Zhou, et~al.
\newblock {H$_2$O}: Heavy-hitter oracle for efficient generative inference of large language models.
\newblock In \emph{Advances in Neural Information Processing Systems}, 2023.
\newblock URL \url{https://arxiv.org/abs/2306.14048}.

\bibitem[Zhu et~al.(2024)Zhu, Duan, Chen, Liu, Feng, Lv, Chuanfu, Lin, and Yang]{zhu2024sampleattention}
Qianchao Zhu, Jiangfei Duan, Chang Chen, Siran Liu, Guanyu Feng, Xin Lv, Xiao Chuanfu, Dahua Lin, and Chao Yang.
\newblock {SampleAttention}: Near-lossless acceleration of long context {LLM} inference with adaptive structured sparse attention.
\newblock \emph{arXiv preprint arXiv:2406.15486}, 2024.
\newblock URL \url{https://arxiv.org/abs/2406.15486}.

\end{thebibliography}
\bibliographystyle{iclr2027_conference}

\appendix
\section{Threshold Calibration}
\label{app:extended-prelim}

BLASST sets the threshold as $\lambda=a/L$, with a factor $a=\alpha e^{\beta S}$ for a
target fraction $S$ of skipped tiles, and fits $\alpha$ and $\beta$ once per model on
RULER sequences from 4K to 64K~\citep{yuan2026blasst}. We instead calibrate $a$ for
each task and length on the evaluation prompts, which needs no labels because the
target is a sparsity. Table~\ref{tab:blasst-calibration} lists the factors that held
50\% sparsity on Qwen2.5-7B. They vary across tasks, from 60 to 381 at 1M, so a
factor fitted once would not hold the same sparsity everywhere.

\begin{table}[ht]
  \caption{\textbf{BLASST's threshold factor, calibrated to 50\% sparsity
  on Qwen2.5-7B.} Each cell is the factor that reached a tile sparsity of
  0.495--0.507 for that task, length, and checkpoint within one or two
  attempts; multi-value reused the multi-query factor.}
  \label{tab:blasst-calibration}
  \centering
  \scriptsize
  \setlength{\tabcolsep}{4pt}
  \renewcommand{\arraystretch}{1.08}
  \begin{tabular}{llrrrr}
    \toprule
    Checkpoint & Task & 128K & 256K & 512K & 1M\\
    \midrule
    Qwen2.5-7B-Instruct    & Passkey                  & 270.3 & 154.7 & 88.9  & 59.6\\
                           & Multi-query, multi-value & 325.1 & 373.3 & 318.1 & 380.7\\
    Qwen2.5-7B-Instruct-1M & Passkey                  & ---   & ---   & 86.0  & 71.0\\
                           & Multi-query, multi-value & ---   & ---   & 167.4 & 146.2\\
    \bottomrule
  \end{tabular}
\end{table}

\section{The Three-Region Recipe \texorpdfstring{$\pack{}_{\mathrm{TR}}$}{TR}}
\label{app:extended-method}

This appendix defines TightRoPE, the three-region \pack{} recipe we denote
$\pack{}_{\mathrm{TR}}$ (Table~\ref{tab:maps}), and the merge of its regions.

\subsection{Regions and Scale}
\label{app:method-regions}

With zero-based positions, trained window $W$, protected sink count $n_s$,
protected local width $\ell$, and middle placement-chunk size $C$, the causal
keys of a query $i\ge W$ partition as
\begin{equation}
  \mathcal{K}^{\mathrm{sink}}_i=\{0,\ldots,n_s-1\},\qquad
  \mathcal{K}^{\mathrm{mid}}_i=\{n_s,\ldots,i-\ell\},\qquad
  \mathcal{K}^{\mathrm{loc}}_i=\{i-\ell+1,\ldots,i\},
  \label{eq:pickpack-partition}
\end{equation}
and the three-region recipe assigns query and key positions
\begin{equation}
  \bigl(\phi_q(i,j),\phi_k(i,j)\bigr)=
  \begin{cases}
    (i,j), & i<W,\\
    (W-1,\,j), & i\geq W,\ j\in\mathcal{K}^{\mathrm{sink}}_i,\\
    (W-1,\,p_L(j)), & i\geq W,\ j\in\mathcal{K}^{\mathrm{mid}}_i,\\
    (i,j), & i\geq W,\ j\in\mathcal{K}^{\mathrm{loc}}_i.
  \end{cases}
  \label{eq:pickpack-position-views}
\end{equation}
The displacement $\phi_q-\phi_k$ then lies in $[W-n_s,\,W-1]$ for sinks,
$[\ell,\,W-n_s-1]$ for middle keys, and $[0,\,\ell-1]$ for local keys, which
together tile exactly the trained range of equation~\ref{eq:valid-pack}. The
recipe also multiplies queries and keys by a magnitude factor
\begin{equation}
  m_i =
  \begin{cases}
    1+\alpha\log(L_{\mathrm{target}}/W), & i\ge W \text{ and } L_{\mathrm{target}}>W,\\
    1, & \text{otherwise},
  \end{cases}
  \label{eq:pickpack-mscale}
\end{equation}
with target length $L_{\mathrm{target}}$ and constant $\alpha$, so the logits of
row $i$ scale by $m_i^2$; rows within the trained window keep $m_i=1$ and are
unchanged.

\subsection{Low-Discrepancy Placement}
\label{app:method-placement}

The placement map $p_L$ of equation~\ref{eq:pickpack-position-views} uses the
number of chunk-start slots and the number of middle chunks,
\begin{equation}
  W_C=W-n_s-\ell-C+1,\qquad
  N_L=\left\lceil\frac{L-n_s-\ell}{C}\right\rceil,
  \label{eq:placement-width}
\end{equation}
the Weyl sequence $\xi_c=\{\tfrac12+c\gamma\}$ for $c\in\{0,\ldots,N_L-1\}$ with
$\gamma=(\sqrt5-1)/2$ (braces denote the fractional part), and its order
statistics $\xi_{(c)}$. A middle key $j$ lies in chunk $c=\lfloor(j-n_s)/C\rfloor$
and is placed at
\begin{equation}
  p_L(j)=n_s+\left\lfloor W_C\,\xi_{(c)}\right\rfloor+(j-n_s-cC),
  \label{eq:sorted-weyl-map}
\end{equation}
which keeps it inside $[n_s,W-\ell-1]$; chunk ranges overlap once $N_L>W_C$.

\subsection{Region Merge}
\label{app:method-executor}

Each region $r\in\{\mathrm{sink},\mathrm{mid},\mathrm{loc}\}$ contributes the
log-normalizer
\begin{equation}
  z_i^{(r)}=\log\!\sum_{j\in\mathcal{A}_i^{(r)}}\exp\bigl(a_{ij}^{(r)}\bigr)
  \label{eq:group-lse}
\end{equation}
over its kept keys $\mathcal{A}_i^{(r)}$ (the full sink or local group, or the
middle keys in kept tiles), and with region outputs $o_i^{(r)}$ the merge is
\begin{equation}
  o_i=\frac{\sum_r \exp(z_i^{(r)})\,o_i^{(r)}}{\sum_r \exp(z_i^{(r)})},
  \label{eq:lse-merge}
\end{equation}
the softmax over the union of the kept keys.

\section{Needle Retrieval on Qwen2.5-7B}
\label{app:experiments}

Table~\ref{tab:qwen25-niah} gives the per-task needle results behind the
Qwen2.5-7B rows of Table~\ref{tab:shipped}, from 128K to one million tokens.

\begin{table}[H]
  \caption{\textbf{RULER needle retrieval from 128K to 1M, Qwen2.5-7B.}
  String-match accuracy over 20, 20, 15, and 10 samples per task at 128K, 256K,
  512K, and 1M (15 at 1M for DCA and $\pick{}_{\mathrm{BL}}\circ\pack{}_{\mathrm{JL}}$\,+\,LogN
  on the 1M checkpoint). DCA on the 1M checkpoint uses its released attention temperature.
  $\pick{}_{\mathrm{BL}}\circ\pack{}_{\mathrm{JL}}$\,+\,LogN runs at 50\% sparsity,
  calibrated per task, and on Qwen2.5-7B-Instruct was run up to 256K. The 1M
  checkpoint is trained to 256K, so its $\pack{}_{\mathrm{JL}}$ rows start at 512K;
  dashes mark cells not run.}
  \label{tab:qwen25-niah}
  \centering
  \scriptsize
  \setlength{\tabcolsep}{2.5pt}
  \setlength{\aboverulesep}{1.5pt}
  \setlength{\belowrulesep}{1.5pt}
  \renewcommand{\arraystretch}{1.05}
  \begin{tabular*}{\textwidth}{@{\extracolsep{\fill}}lrrrrrrrrrrrr@{}}
    \toprule
    & \multicolumn{4}{c}{Passkey $\uparrow$} & \multicolumn{4}{c}{Multi-query $\uparrow$} & \multicolumn{4}{c}{Multi-value $\uparrow$}\\
    \cmidrule(lr){2-5}\cmidrule(lr){6-9}\cmidrule(lr){10-13}
    Method & 128K & 256K & 512K & 1M & 128K & 256K & 512K & 1M & 128K & 256K & 512K & 1M\\
    \midrule
    \multicolumn{13}{@{}l}{\emph{Qwen2.5-7B-Instruct} ($W{=}32$K)}\\
    YaRN $\times$4                       & 100 & 100 & 100 & 0  & 79 & 45 & 5  & 0 & 66 & 39 & 2  & 0\\
    DCA                                  & 100 & 100 & 80  & 70 & 88 & 62 & 2  & 0 & 66 & 35 & 0  & 0\\
    $\pack{}_{\mathrm{JL}}$              & 100 & 90  & 80  & 60 & 85 & 0  & 0  & 0 & 68 & 0  & 0  & 0\\
    $\pick{}_{\mathrm{BL}}\circ\pack{}_{\mathrm{JL}}$\,+\,LogN  & 100 & 95  & --- & --- & 95 & 69 & --- & --- & 74 & 53 & --- & ---\\
    \midrule
    \multicolumn{13}{@{}l}{\emph{Qwen2.5-7B-Instruct-1M} (trained to 256K)}\\
    No extension                         & 100 & 100 & 100 & 0   & 100 & 97 & 45 & 0  & 85 & 76 & 30 & 0\\
    DCA                                  & 100 & 100 & 100 & 100 & 100 & 97 & 90 & 75 & 89 & 78 & 70 & 52\\
    $\pack{}_{\mathrm{JL}}$              & --- & --- & 93  & 100 & --- & --- & 95 & 82 & --- & --- & 68 & 47\\
    $\pick{}_{\mathrm{BL}}\circ\pack{}_{\mathrm{JL}}$\,+\,LogN  & --- & --- & 87 & 100 & --- & --- & 98 & 92 & --- & --- & 78 & 58\\
    \bottomrule
  \end{tabular*}
\end{table}

\end{document}